\pdfoutput=1
\documentclass[letterpaper]{article}
\makeatletter
\let\chord@addcontentsline\addcontentsline
\makeatother
\usepackage{aaai2027}
\usepackage[hyphens]{url}
\usepackage{graphicx}
\usepackage{natbib}
\usepackage{caption}
\usepackage{booktabs}

\usepackage{amsmath}
\usepackage{amssymb}

\usepackage{multirow}
\usepackage{xcolor}
\usepackage{colortbl}
\usepackage{bm}
\usepackage{algorithm}
\usepackage{algorithmic}

\definecolor{tablegray}{gray}{0.93}

\title{CHORD: A State-Space EEG Foundation Model \\ with Low-Rank Cross-Channel Coupling}
\author{Ah-Yeong Jeong, Heung-Il Suk\textsuperscript{\(\dagger\)}}
\affiliations{
  Department of Artificial Intelligence, Korea University, Seoul, Republic of Korea\\
  wjddkdud6469@korea.ac.kr, hisuk@korea.ac.kr
}

\begin{document}

\maketitle
\begingroup
\renewcommand{\thefootnote}{\fnsymbol{footnote}}
\footnotetext[2]{Corresponding Author}
\endgroup

\begin{abstract}
  Electroencephalography (EEG) non-invasively records brain activity with millisecond-scale temporal resolution, and advances in deep learning have broadened its use across clinical and brain--computer interface (BCI) applications.
  Recent EEG foundation models have shown that self-supervised pretraining on
  large unlabeled corpora yields representations that transfer across diverse
  downstream tasks. However, most use Transformer backbones, whose computational
  cost scales quadratically with sequence length. In response, approaches based on structured state-space models (SSMs) have emerged as an efficient alternative for long EEG recordings; however, such approaches either operate on a fixed channel subset or flatten channels into an arbitrary sequence, limiting their ability to explicitly model spatial organization and dynamic interactions across channels. To address these limitations, we introduce \textbf{CHORD}, an EEG
  foundation model that jointly captures channel-specific temporal dynamics and
  cross-channel interactions. Its \emph{Cross-Channel Low-Rank Coupling} (CLC)
  coordinates recurrent channel states through a dynamically weighted shared core,
  inducing a diagonal-plus-low-rank transition Jacobian.
  This structure keeps the resulting recurrence tractable within a Newton-linearized scan, preserving time-parallel computation and supporting scalable pretraining.
  We pretrain CHORD on a large and heterogeneous EEG corpus and evaluate it
  on 13 downstream tasks across 17 public datasets. Against a broad range of
  task-specific methods and EEG foundation models, CHORD achieves state-of-the-art
  performance on most datasets, demonstrating strong transfer across clinical and
  BCI settings.
\end{abstract}

\begin{links}
    \link{Code}{https://github.com/ku-milab/CHORD}
\end{links}

\begin{figure*}[t]
  \centering
  \includegraphics[width=0.95\textwidth]{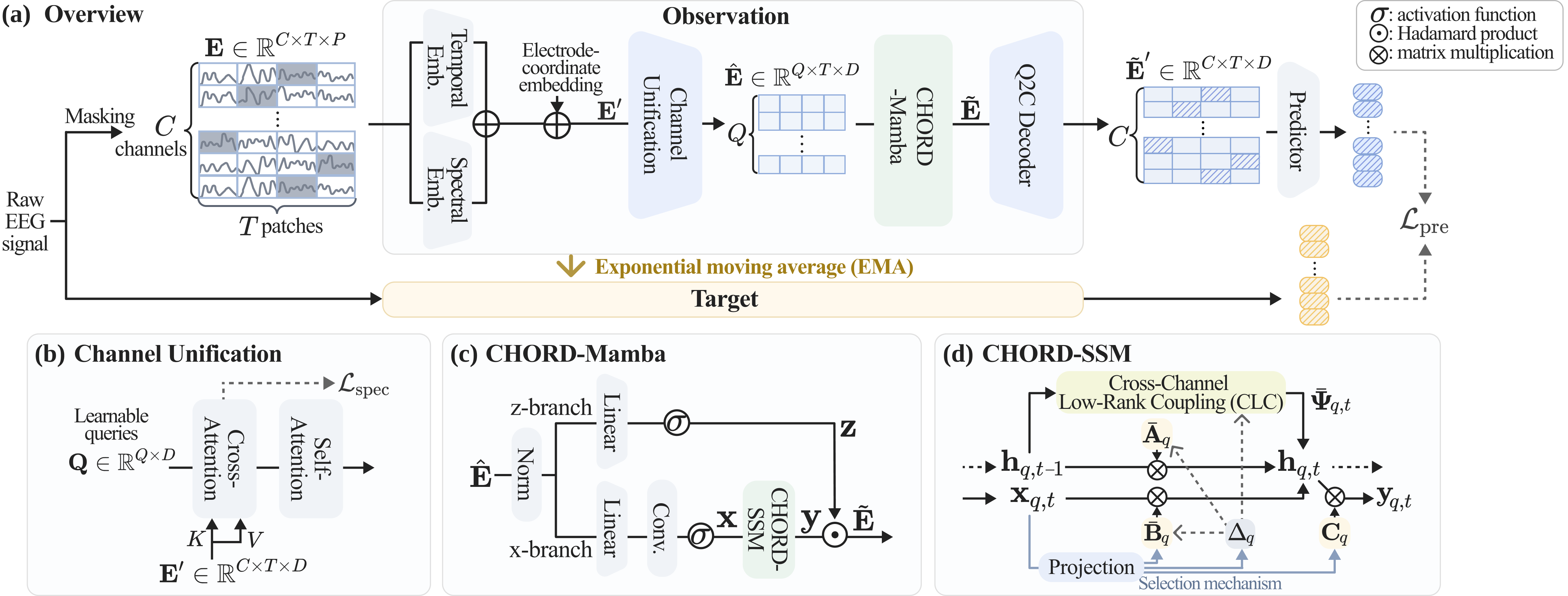}
  \caption{Overview of CHORD.
  \textbf{(a)}
  The observation branch maps masked EEG patches to $Q$ latent channels and
  processes them with CHORD-Mamba.
  Both branches restore electrode-level tokens through $Q$-to-$C$ (Q2C)
  decoding; the observation-side predictor estimates masked targets from the EMA
  target branch.
  \textbf{(b)} Channel unification maps heterogeneous electrode layouts into a fixed latent-channel space through coordinate-conditioned cross-attention.
  \textbf{(c)} CHORD-Mamba combines a CHORD-SSM branch with a parallel gating branch that modulates its output.
\textbf{(d)} Within CHORD-SSM, CLC dynamically aggregates latent-channel states into a shared core and injects the resulting coupling through each channel's selective dynamics.
  }
  \label{fig:arch}
\end{figure*}
\section{Introduction}
\label{sec:intro}

Electroencephalography (EEG) non-invasively records electrical brain activity with high temporal resolution~\cite{he2018electrophysiological} and has been widely used in clinical assessment and brain--computer interfaces (BCIs)~\cite{wolpaw2002bci}.
Within these applications, advances in deep learning~\cite{craik2019deep} have enabled task-specific models to achieve strong performance in seizure detection, sleep staging, affective-state recognition~\cite{wang2023emotion}, and motor imagery.
For example, EEGNet~\cite{lawhern2018eegnet} uses a compact architecture
with depthwise and separable convolutions to learn temporal and spatial filters;
SPaRCNet~\cite{jing2023development} uses densely connected convolutions for
seizure and rhythmic or periodic pattern classification in clinical EEG; and
ContraWR~\cite{yang2023self} learns
self-supervised time--frequency representations for sleep staging.
CNN-Transformer~\cite{peh2022transformer} combines local convolutional features
with Transformer context for artifact detection, FFCL~\cite{li2022motor} fuses
parallel CNN and long short-term memory (LSTM) features for motor imagery, and
ST-Transformer~\cite{song2021transformer} models spatial and temporal
dependencies through attention for emotion recognition.

However, transfer across EEG datasets remains challenging because cohort
composition and channel configuration vary substantially, while supervision is
typically tied to a specific task and dataset~\cite{yang2023biot}.
Recently, EEG foundation models have emerged that address these limitations through self-supervised pretraining on large amounts of unlabeled recordings, followed by fine-tuning for downstream clinical and BCI applications~\cite{kostas2020bendr}.
For example, LaBraM~\cite{jiang2024large} predicts masked discrete neural
codes; CBraMod~\cite{wang2025cbramod} separates spatial and temporal dependencies
through criss-cross attention; CSBrain~\cite{zhou2025csbrain} applies structured
sparse attention across cross-scale spatiotemporal tokens; and
LUNA~\cite{doner2025luna} addresses variation in electrode layouts by using
cross-attention to map an arbitrary montage onto a fixed set of latent channels.
These models have been shown to generalize across heterogeneous recording conditions, outperforming task-specific counterparts on a broad range of downstream tasks.

Despite this progress, most EEG foundation models rely on Transformer-based
backbones~\cite{vaswani2017attention}, whose standard self-attention scales
quadratically with sequence length and can become costly for long, densely
sampled EEG recordings.
Recently, structured state-space models (SSMs), particularly Mamba~\cite{gu2023mamba}, have emerged as an efficient alternative by capturing long-range dependencies through a selective scan whose cost grows linearly with sequence length~\cite{zhu2024vision}.
These properties have motivated their application to long, continuously sampled EEG recordings~\cite{weng2026statemamba}.
For example, EEGMamba~\cite{wang2025eegmamba} adopts a bidirectional Mamba
encoder, whereas LuMamba~\cite{broustail2026lumamba} combines it with a
topology-invariant input encoding; both perform competitively with
Transformer-based counterparts.
However, existing SSM-based approaches commonly restrict inputs to a fixed subset of electrodes or flatten channels into an arbitrarily ordered sequence, and thus do not explicitly model time-varying cross-channel interactions.

To address these limitations, we introduce \textbf{CHORD} (\textbf{C}ross-c\textbf{H}annel l\textbf{O}w-\textbf{R}ank \textbf{D}ynamics), an EEG foundation model that jointly models the temporal evolution of each channel and their cross-channel interactions within a selective SSM while supporting parallel computation over time.
CHORD first maps heterogeneous electrode layouts into a fixed latent-channel
space, following prior work~\cite{doner2025luna}. CHORD-SSM then assigns a
recurrent state to each latent channel, and the \emph{Cross-Channel Low-Rank
Coupling} (CLC) coordinates these states through a dynamically weighted shared
core, inducing a diagonal-plus-low-rank (DPLR) transition Jacobian.
The resulting structure enables the coupled recurrence to be computed efficiently
in parallel over time using a Newton-linearized scan.
Using this scalable formulation, we pretrain CHORD on a large and heterogeneous
EEG corpus and evaluate it on 13 downstream tasks across 17 datasets spanning
clinical and BCI settings, achieving state-of-the-art performance on most
datasets.

In summary, our main contributions are as follows:
\begin{enumerate}
  \item
    We introduce \textbf{CHORD}, an EEG foundation model whose CLC coordinates latent-channel states through a dynamically weighted shared core. This mechanism incorporates cross-channel spatial context while preserving channel-specific temporal dynamics.
  \item
    We show that CLC induces a DPLR transition Jacobian and design a structure-aware scan that exploits this factorization. This combination enables efficient time-parallel evaluation of the coupled recurrence, supporting scalable pretraining on large EEG corpora.
  \item
    We pretrain CHORD on approximately 22,361 hours of EEG from 12,666 subjects and evaluate it on \textbf{13 downstream tasks across 17 public datasets}. Against a broad range of task-specific methods and EEG foundation models, CHORD attains state-of-the-art performance on most datasets.
\end{enumerate}

\section{Methodology}
\label{sec:method}

\subsection{Background}
\label{sec:prelim}

\paragraph{Structured State-Space Models.}

Given a one-dimensional input signal $x(t)\in\mathbb{R}$, an SSM produces
an output $y(t)\in\mathbb{R}$ through a latent state
$\mathbf{h}(t)\in\mathbb{R}^{N}$ governed by the continuous-time dynamics
\begin{equation}
  \frac{\mathrm{d}\mathbf{h}(t)}{\mathrm{d}t}
  = \mathbf{A}\mathbf{h}(t)+\mathbf{B}x(t),
  \quad
  y(t)=\mathbf{C}^{\top}\mathbf{h}(t)+d x(t).
  \label{eq:ssm_cont}
\end{equation}
Here, $N$ denotes the state dimension.
$\mathbf{A}\in\mathbb{R}^{N\times N}$ controls the state evolution, while
$\mathbf{B},\mathbf{C}\in\mathbb{R}^{N}$ write to and read from the state,
respectively, and $d\in\mathbb{R}$ denotes a direct feedthrough term.
Under zero-order hold (ZOH) with step size $\Delta_t$, the system
becomes
\begin{equation}
  \begin{gathered}
    \mathbf{h}_t
      = \bar{\mathbf{A}}_t\mathbf{h}_{t-1}
       + \bar{\mathbf{B}}_t x_t, \quad
     y_t = \mathbf{C}_t^{\top}\mathbf{h}_t + d x_t, \\
    \bar{\mathbf{A}}_t
      = e^{\Delta_t\mathbf{A}}, \quad
     \bar{\mathbf{B}}_t
      = (\Delta_t\mathbf{A})^{-1}
         (\bar{\mathbf{A}}_t-\mathbf{I})\Delta_t\mathbf{B}_t .
  \end{gathered}
  \label{eq:ssm_disc}
\end{equation}
Mamba~\cite{gu2023mamba} parameterizes $\Delta_t$, $\mathbf{B}_t$, and
$\mathbf{C}_t$ as functions of the current input, yielding selective,
input-dependent state-space dynamics. For a $D$-dimensional input, Mamba
maintains an $N$-dimensional state for each feature and parameterizes the
corresponding transition matrix $\mathbf{A}$ as diagonal. This structure
makes the resulting $DN$ state coordinates independent under the linear
transition, allowing the affine updates to be evaluated over time by an
associative prefix scan.

\paragraph{Newton-Based Parallelization.}

Structured linear recurrences enable efficient parallelization, but the
standard selective scan does not directly extend to nonlinear recurrent
dynamics. Following ParaRNN~\cite{danieli2025pararnn}, a nonlinear recurrence
$\mathbf{h}_t=f_{\theta}(\mathbf{h}_{t-1},x_t)$ can instead be evaluated by solving
for its complete trajectory, where $f_{\theta}$ denotes the recurrent transition.
Collecting the states as
$\mathbf{h}_{1:T}=[\mathbf{h}_1;\ldots;\mathbf{h}_T]$, we define
\begin{equation}
  \begin{gathered}
    \mathcal{F}_t(\mathbf{h}_{1:T})
      = \mathbf{h}_t-f_{\theta}(\mathbf{h}_{t-1},x_t),\\
    \mathcal{F}(\mathbf{h}_{1:T})
      = [\mathcal{F}_1;\ldots;\mathcal{F}_T]
      = \mathbf{0}.
  \end{gathered}
  \label{eq:newton_root}
\end{equation}
At Newton step $k$, the system is linearized around the current trajectory
$\mathbf{h}^{(k)}_{1:T}$, and the correction
$\delta\mathbf{h}^{(k)}_{1:T}$ is obtained by solving
\begin{equation}
  \mathbf{J}_{\mathcal F}(\mathbf{h}^{(k)}_{1:T})
  \,\delta\mathbf{h}^{(k)}_{1:T}
  =-\mathcal F(\mathbf{h}^{(k)}_{1:T}),
  \label{eq:newton_system}
\end{equation}
where $\mathbf{J}_{\mathcal F}$ is the Jacobian of the trajectory-level residual.
Because each residual depends only on two adjacent states,
$\mathbf{J}_{\mathcal F}$ is block-bidiagonal, and solving the linear system
reduces to
\begin{equation}
  \begin{gathered}
    \delta\mathbf{h}^{(k)}_t
      = \mathbf{J}_t\delta\mathbf{h}^{(k)}_{t-1}
       + \mathbf{r}^{(k)}_t,\\
    \mathbf{J}_t
      = \frac{\partial\mathbf{h}_t}{\partial\mathbf{h}_{t-1}},
  \end{gathered}
  \label{eq:newton_scan}
\end{equation}
where $\mathbf{r}^{(k)}_t$ is the residual at step $t$ and $\mathbf{J}_t$ is the
per-step transition Jacobian.
The correction therefore follows an affine recurrence and admits a parallel
prefix scan. Its practical cost is governed by the structure of the per-step Jacobian
$\mathbf{J}_t$. CHORD exploits this observation by introducing cross-channel
dependence while retaining a structured, rather than dense, Jacobian.

\subsection{Architecture Overview}

Figure~\ref{fig:arch} summarizes CHORD. Temporal and spectral encoders first map
EEG patches to coordinate-aware electrode tokens. Channel unification then maps each
recording-specific montage to $Q$ latent-channel sequences.
CHORD-Mamba blocks combine a CHORD-SSM branch with a parallel gating branch
that modulates the CHORD-SSM output. Within CHORD-SSM, CLC couples latent-channel states
through a shared core to coordinate their recurrent dynamics.
During pretraining, a
$Q$-to-$C$ (Q2C) decoder maps the latent channels back to electrode tokens for
masked target prediction; downstream tasks use pooled encoder features with a
task-specific head.

\subsection{Temporal--Spectral EEG Tokenization}
\label{sec:embed}

Given an EEG segment divided into $T$ non-overlapping patches of length $P$,
we denote the patched input by $\mathbf{E}\in\mathbb{R}^{C\times T\times P}$.
A convolutional encoder
captures local waveform structure, while a multilayer perceptron (MLP) projects the magnitude and phase of
the patch-wise fast Fourier transform. We add these temporal and spectral features to a projected
sinusoidal encoding of the electrode coordinate $\mathbf{p}_c$, producing
coordinate-aware tokens $\mathbf{E}'\in\mathbb{R}^{C\times T\times D}$.

\subsection{Channel Unification Module}
\label{sec:luna}

We map heterogeneous electrode layouts to a fixed set of $Q$ latent channels
using cross-attention, following prior work~\cite{doner2025luna}. At each patch, learnable
queries $\mathbf{Q}\in\mathbb{R}^{Q\times D}$ first attend to the coordinate-aware
electrode tokens as keys and values and are then refined through self-attention,
producing $\hat{\mathbf{E}}\in\mathbb{R}^{Q\times T\times D}$. Because the queries are shared
across recordings, the module yields a consistent latent-channel space without
discarding electrodes or imposing an arbitrary channel order.

\subsection{CHORD-Mamba: Coupling Latent-Channel Dynamics through a Low-Rank Shared Core}

Each CHORD-Mamba block comprises two branches.
After pre-normalization, the main branch applies a temporal convolution to
produce $\mathbf{x}\in\mathbb{R}^{Q\times T\times D}$, which CHORD-SSM then
processes along the time axis.
A parallel branch produces
$\mathbf{z}\in\mathbb{R}^{Q\times T\times D}$ and gates the CHORD-SSM output
to produce
$\tilde{\mathbf{E}}\in\mathbb{R}^{Q\times T\times D}$.
Unlike a channel-independent SSM, CHORD-SSM maintains a
separate recurrent state for each latent channel and coordinates these states through CLC.
The interaction therefore enters the recurrent update and can influence subsequent
temporal dynamics, rather than mixing channels only after temporal encoding.

\subsubsection{CHORD-SSM: A Selective State-Space Recurrence with Cross-Channel Coupling.}

For latent channel $q$, CHORD-SSM maintains a state
$\mathbf{h}_{q}(t)\in\mathbb{R}^{N}$ driven by
$\mathbf{x}_{q}(t)\in\mathbb{R}^{D}$:
\begin{equation}
  \begin{gathered}
    \frac{\mathrm{d}\mathbf{h}_{q}(t)}{\mathrm{d}t}
      = \mathbf{A}_{q}\mathbf{h}_{q}(t)
       + \mathbf{B}_{q}(t)\mathbf{x}_{q}(t)
       + \boldsymbol{\Psi}(t), \\
    \mathbf{y}_{q}(t)
      = \mathbf{C}_{q}(t)\mathbf{h}_{q}(t)
       + d_q\mathbf{x}_{q}(t).
  \end{gathered}
  \label{eq:clumamba_cont}
\end{equation}
Here, $\mathbf{A}_q\in\mathbb{R}^{N\times N}$ is the state-transition matrix
for latent channel $q$.
The maps
$\mathbf{B}_{q}(t)\in\mathbb{R}^{N\times D}$ and
$\mathbf{C}_{q}(t)\in\mathbb{R}^{D\times N}$ are the input and output projections, and
$d_{q}\in\mathbb{R}$ denotes a direct input--output path.
The term $\boldsymbol{\Psi}(t)\in\mathbb{R}^{N}$ provides the shared
cross-channel coupling.
The step size and the input and output projections are generated from the
current input, making the recurrence selective:
\begin{equation}
  \begin{gathered}
    \Delta_{q,t}
       = \operatorname{softplus}
        \bigl(f_{\Delta,q}(\mathbf{x}_{q,t})+\epsilon_q\bigr),\\
    \mathbf{B}_{q,t}
      = f_B(\mathbf{x}_{q,t}), \quad
    \mathbf{C}_{q,t}
      = f_C(\mathbf{x}_{q,t}),
  \end{gathered}
  \label{eq:selective_params}
\end{equation}
where $f_{\Delta,q}$, $f_{B}$, and $f_{C}$ are learned projections and
$\epsilon_{q}$ is a channel-specific bias. Discretizing with ZOH then gives
\begin{equation}
  \begin{gathered}
    \mathbf{h}_{q,t}
      = \bar{\mathbf{A}}_{q,t}\mathbf{h}_{q,t-1}
       + \bar{\mathbf{B}}_{q,t}\mathbf{x}_{q,t}
       + \bar{\boldsymbol{\Psi}}_{q,t}, \\
    \mathbf{y}_{q,t}
      = \mathbf{C}_{q,t}\mathbf{h}_{q,t}
       + d_q\mathbf{x}_{q,t},
  \end{gathered}
  \label{eq:clumamba_disc}
\end{equation}
where the discretized maps are defined over the interval $\Delta_{q,t}$ as
\begin{equation}
  \begin{gathered}
    \bar{\mathbf{A}}_{q,t}
      = e^{\Delta_{q,t}\mathbf{A}_q}, \\
    \bar{\mathbf{B}}_{q,t}
      = (\Delta_{q,t}\mathbf{A}_q)^{-1}
         (\bar{\mathbf{A}}_{q,t}-\mathbf{I})
         \Delta_{q,t}\mathbf{B}_{q,t}, \\
    \bar{\boldsymbol{\Psi}}_{q,t}
      = (\Delta_{q,t}\mathbf{A}_q)^{-1}
         (\bar{\mathbf{A}}_{q,t}-\mathbf{I})
         \Delta_{q,t}\boldsymbol{\Psi}_t .
  \end{gathered}
  \label{eq:clumamba_maps}
\end{equation}
The derivation is given in Suppl.~B.1. Although
$\boldsymbol{\Psi}_t$ is shared across channels, its ZOH-discretized injection
$\bar{\boldsymbol{\Psi}}_{q,t}$ depends on $\mathbf{A}_q$ and the selective step
size $\Delta_{q,t}$. Each channel therefore incorporates the shared context
through its own transition dynamics. In contrast to the per-feature Mamba state
layout, CHORD-SSM maintains a single
$N$-dimensional state for each latent channel, reducing the cost of the recurrence while preserving channel-specific temporal dynamics.

\paragraph{Cross-Channel Low-Rank Coupling.}
\label{sec:clc}

To model interactions among latent channels, CLC coordinates their states through
a shared $N$-dimensional core.
At patch $t$, it scores each channel based on its previous state and
normalizes the resulting values across channels:
\begin{equation}
  e_{q,t} = \mathbf{w}^{\top}\mathbf{h}_{q,t-1}, \quad
  \boldsymbol{\alpha}_{t} = \operatorname{softmax}(e_{1,t},\ldots,e_{Q,t}),
  \label{eq:clc_score}
\end{equation}
and the channel states are combined under the resulting weights to form the core
vector
\begin{equation}
  \bar{\mathbf{h}}_{t-1} = \sum_{q=1}^{Q}\alpha_{q,t}\,\mathbf{h}_{q,t-1}.
  \label{eq:clc_pool}
\end{equation}
The weights $\alpha_{q,t}$ vary over time, allowing the core to emphasize
different latent channels as the recording evolves.
The pooled state is passed through a gated linear unit (GLU)~\cite{dauphin2017language} to form the coupling vector
\begin{equation}
  \boldsymbol{\Psi}_{t}
  = \tanh\!\left(
      \operatorname{GLU}\!\left(
        \mathbf{W}_{g}\operatorname{Norm}(\bar{\mathbf{h}}_{t-1})
        +\mathbf{b}_{g}
      \right)
    \right).
  \label{eq:clc_core}
\end{equation}
The gate controls which state components contribute to the coupling, while the
outer $\tanh$ bounds their magnitude. This vector enters every latent channel through
$\bar{\boldsymbol{\Psi}}_{q,t}$, allowing each channel to incorporate cross-channel
context while retaining its own transition and selective dynamics.

\paragraph{Low-Rank Transition Structure.}
\label{sec:woodbury}

Because $\boldsymbol{\Psi}_t$ is computed from the aggregated previous
channel states, the coupled recurrence becomes nonlinear, precluding direct use
of the standard selective scan.
To retain parallel computation, we combine the Newton-based parallelization
with the low-rank structure induced by the shared core.
Stacking the channel states as
$\mathbf{H}_t=[\mathbf{h}_{1,t};\ldots;\mathbf{h}_{Q,t}]$, the per-step
Jacobian decomposes into a block-diagonal transition and a core-mediated
correction:
\begin{equation}
  \mathbf{J}_t
  =\frac{\partial\mathbf{H}_t}{\partial\mathbf{H}_{t-1}}
  =\mathbf{D}_t+\mathbf{U}_t\mathbf{V}_t^{\top},
  \label{eq:dplr_jacobian}
\end{equation}
where
\begin{equation}
  \begin{gathered}
    \mathbf{D}_t
      =\operatorname{blockdiag}
        \bigl(\bar{\mathbf{A}}_{1,t},\ldots,\bar{\mathbf{A}}_{Q,t}\bigr),\\
    \mathbf{U}_t
      =\left[
        \frac{\partial\bar{\boldsymbol{\Psi}}_{q,t}}
             {\partial\bar{\mathbf{h}}_{t-1}}
        \right]_{q=1}^{Q},
    \quad
    \mathbf{V}_t^{\top}
      =\frac{\partial\bar{\mathbf{h}}_{t-1}}
             {\partial\mathbf{H}_{t-1}} .
  \end{gathered}
  \label{eq:dplr_factors}
\end{equation}
The block-diagonal term contains the independent channel transitions, while
\(\mathbf V_t^\top\) maps stacked-state perturbations into the
\(N\)-dimensional core and \(\mathbf U_t\) maps the resulting core perturbation
back to each channel according to its discretized dynamics. Consequently, the cross-channel
correction has rank at most \(N\), independently of \(Q\).
This DPLR factorization retains the cross-channel derivatives introduced by
CLC without materializing the per-step Jacobian as a dense $QN\times QN$ matrix.
It also distinguishes CLC from existing recurrences. Mamba keeps channels
independent, so its transition is diagonal and channels never interact within
the recurrence, while the Newton-based parallelization of ParaRNN is efficient
only when the per-step Jacobian is diagonal. CLC introduces dynamic
cross-channel interaction into the recurrence yet confines it to a rank-$N$
correction of a block-diagonal transition, keeping the coupled recurrence
efficiently parallelizable.

Building on the standard binary-tree construction for parallel prefix
scans~\cite{ladner1980parallel}, we exploit this factorization using a
structure-aware scheme that retains the DPLR factors through the lower tree
levels and represents composed intermediates densely only at upper levels,
where fewer nodes remain.
This reduces scan computation and memory relative to composing all intermediate
transitions densely; Suppl.~C.1 provides further details.
We fix the number of Newton iterations to three at every sequence length. After
training, the residual reaches the numerical floor within these iterations,
with closely aligned trajectories from 256 to 2,048 patches, and the parallel
outputs match sequential evaluation up to single-precision round-off
(Suppl.~C.2).

\subsection{Masked Latent Prediction}
\label{sec:pretrain}

We pretrain CHORD by predicting latent representations of masked EEG patches
within the joint-embedding predictive framework~\cite{assran2023self}. The
observation encoder processes a masked recording, while its exponential-moving-average
(EMA) target counterpart processes the intact input.
Both branches map their latent-channel outputs $\tilde{\mathbf{E}}$ back to
electrode tokens $\tilde{\mathbf{E}}'$ through Q2C decoding with learnable
electrode-label queries shared across datasets~\cite{doner2025luna}.
A predictor applied only to the observation branch then estimates the target
tokens. We define $\mathcal{L}_{\mathrm{pre}}$ as the smooth-$\ell_1$
distance between the observation predictions and stop-gradient target tokens at
masked electrode--patch positions.

Additionally, we encourage the queries of
the channel unification module to attend to complementary electrode
patterns~\cite{doner2025luna}.
Let $\boldsymbol{\Pi}\in\mathbb{R}^{Q\times C}$ denote the corresponding
head-averaged attention weights over the input channels for a given patch. We define
\begin{equation}
  \mathcal{L}_{\mathrm{spec}}
  =\frac{1}{Q(Q-1)}
   \sum_{q\neq q'}
   \left[
     (\boldsymbol{\Pi}\boldsymbol{\Pi}^{\top})_{q,q'}
   \right]^2.
  \label{eq:spec_loss}
\end{equation}
This quantity is averaged over all examples and patches in the minibatch.
The complete objective is
$\mathcal{L}=\mathcal{L}_{\mathrm{pre}}
+\lambda_{\mathrm{spec}}\mathcal{L}_{\mathrm{spec}}$.
For downstream tasks, the Q2C decoder and predictor are discarded, and the
pooled encoder representations are passed to a task-specific MLP head.

\section{Experiments}
\label{sec:experiments}

\subsection{Experimental Setup}

\paragraph{Pretraining Datasets.}
\label{sec:pretrain_data}

We pretrain CHORD on nine datasets comprising approximately 22,361 hours of EEG
($\sim$1.5\,TB) from 12,666 subjects. The corpus combines the Temple University
Hospital General EEG Corpus (TUEG)~\cite{obeid2016temple} with higher-density
non-clinical recordings spanning clinical, sleep, cognitive, and affective paradigms,
thereby covering diverse electrode layouts. We resample all recordings to 200\,Hz,
split them into 30-second segments, and normalize each channel
following prior work~\cite{jiang2024large,ouahidi2025reve}. Suppl.~E details the corpus and
preprocessing.

\paragraph{Downstream Tasks and Datasets.}

We evaluate CHORD on 17 public datasets covering 13 diverse clinical and
BCI tasks (Table~\ref{tab:downstream}): \textit{motor imagery} (BCIC-IV-2a); \textit{emotion recognition}
(FACED, SEED-V, DREAMER); \textit{seizure detection} (CHB-MIT, Siena); \textit{sleep staging}
(HMC, Sleep-EDFx); \textit{imagined speech} (BCIC2020-3); \textit{vigilance estimation}
(SEED-VIG); \textit{Alzheimer's disease
detection} (APAVA); \textit{mental-disorder screening}
(Mumtaz2016); \textit{event-type classification} (TUEV); \textit{abnormality screening} (TUAB);
\textit{slowing-event classification} (TUSL); \textit{workload estimation} (Workload); and
\textit{P300 target detection} (P300-Speller).
To ensure fair comparisons, we follow the train/validation/test splits
established in prior EEG foundation-model
studies~\cite{wang2025cbramod,jiang2024large,yang2023biot}
and exclude identified downstream participants from the pretraining corpus.
Suppl.~F summarizes the dataset characteristics and task
definitions.

\begin{table}[t]
  \centering
  {\small
  \begin{tabular}{llcc}
    \toprule
    \textbf{Task} & \textbf{Dataset} & \textbf{Ch.} & \textbf{Labels} \\
    \midrule
    \multirow{1}{*}{I. Motor imagery}
      & BCIC-IV-2a      & 22 & 4-class \\
    \midrule
    \multirow{3}{*}{II. Emotion}
      & FACED           & 30 & 9-class \\
      & SEED-V          & 62 & 5-class \\
      & DREAMER         & 14 & 2-class \\
    \midrule
    \multirow{2}{*}{III. Seizure detection}
      & CHB-MIT         & 16 & 2-class \\
      & Siena           & 29 & 2-class \\
    \midrule
    \multirow{2}{*}{IV. Sleep staging}
      & HMC             & 4  & 5-class \\
      & Sleep-EDFx      & 2 & 5-class \\
    \midrule
    V. Imagined speech
      & BCIC2020-3      & 64 & 5-class \\
    \midrule
    VI. Vigilance
      & SEED-VIG        & 17 & regression \\
    \midrule
    VII. Alzheimer's
      & APAVA & 16 & 2-class \\
    \midrule
    VIII. Mental disorder
      & Mumtaz2016      & 19 & 2-class \\
    \midrule
    IX. Event type
      & TUEV            & 16 & 6-class \\
    \midrule
    X. Abnormality
      & TUAB            & 16 & 2-class \\
    \midrule
    XI. Slowing events
      & TUSL            & 16 & 3-class \\
    \midrule
    XII. Workload
      & Workload        & 19 & 2-class \\
    \midrule
    XIII. P300 detection
      & P300-Speller & 8 & 2-class \\
    \bottomrule
  \end{tabular}}
  \caption{Overview of the downstream tasks.}
  \label{tab:downstream}
\end{table}

\begin{table}[h]
  \centering
  {\small
  \begin{tabular}{l c c}
    \toprule
    \textbf{Method} & \textbf{Size} & \textbf{Macro-avg.} \\
    \midrule
    \rowcolor{tablegray}
    \multicolumn{3}{l}{\textit{Task-specific models}} \\
    \midrule
    EEGNet & 4K & 0.577 \\
    SPaRCNet & 790K & 0.576 \\
    ContraWR & 1.6M & 0.603 \\
    CNN-Transformer & 3.2M & 0.573 \\
    FFCL & 2.4M & 0.573 \\
    ST-Transformer & 3.5M & 0.567 \\
    \midrule
    \rowcolor{tablegray}
    \multicolumn{3}{l}{\textit{EEG foundation models}} \\
    \midrule
    BIOT & 3.2M & 0.635 \\
    LaBraM-Base & 5.8M & 0.630 \\
    CBraMod & 4.0M & 0.675 \\
    CSBrain & 8.9M & \underline{0.691} \\
    REVE-Large & 390M & 0.680 \\
    LUNA-Huge & 311M & 0.671 \\
    EEGMamba & 3.3M & 0.643 \\
    LuMamba-Tiny & 4.6M & 0.632 \\
    \midrule
    CHORD-Base & 5.8M & 0.689 \\
    CHORD-Large & 27.7M & \textbf{0.722} \\
    \bottomrule
  \end{tabular}}
  \caption{Macro-average of the primary metric over the 17 datasets. Best in \textbf{bold}; second-best \underline{underlined}.}
  \label{tab:main_avg}
\end{table}

\paragraph{Evaluation Metrics.}

We report balanced accuracy (BAcc), Cohen's \(\kappa\), and weighted F1 (W-F1) for multi-class tasks; BAcc, area under the precision--recall curve (AUC-PR), and area under the receiver operating characteristic curve (AUROC) for binary tasks; and Pearson correlation (PCC), \(R^2\), and root-mean-square error (RMSE) for vigilance regression. BAcc is primary except for vigilance regression, which uses PCC.
We report means over five seeds.

\begin{figure*}[t]
  \centering
  \includegraphics[width=\textwidth]{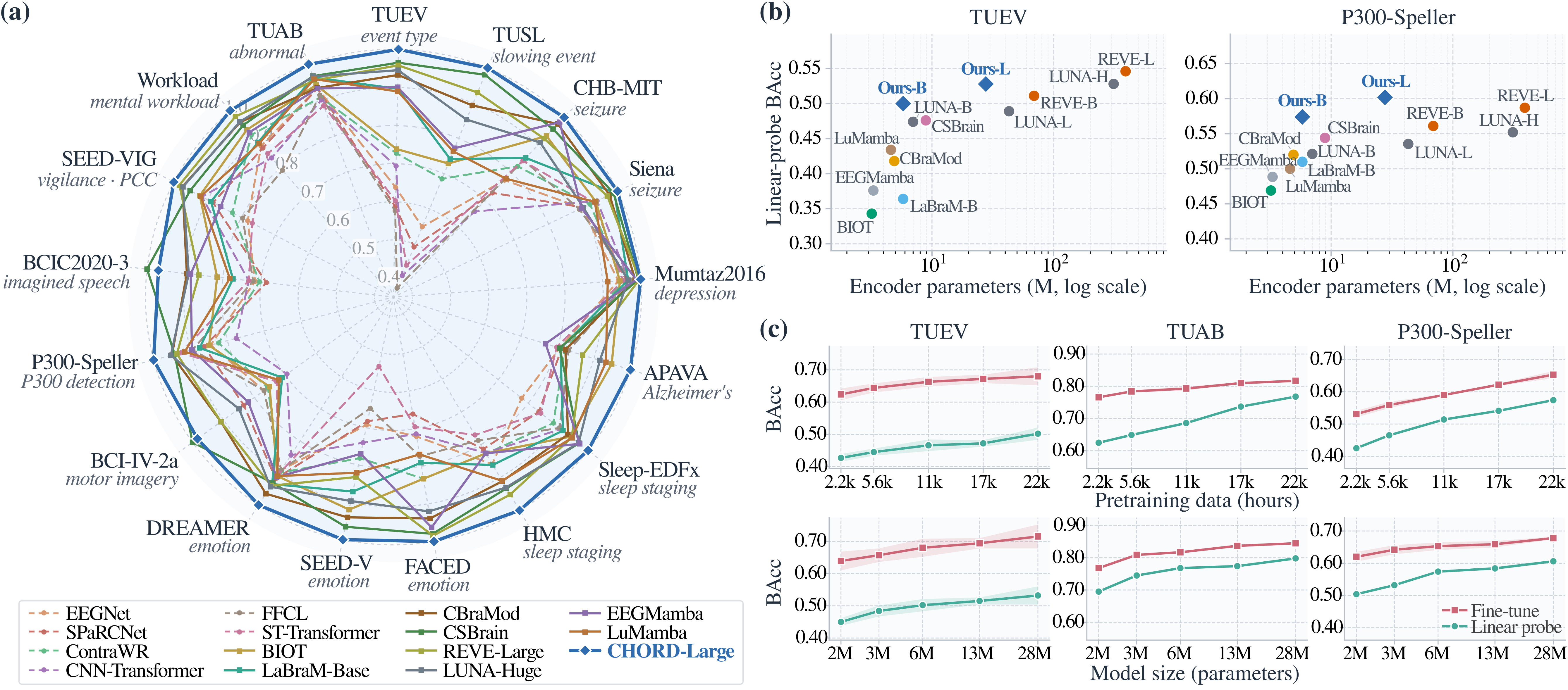}
  \caption{CHORD performance and scaling. (a)~Fine-tuning on 17 datasets
    (BAcc; PCC for SEED-VIG), max-normalized per dataset for clarity.
    (b)~Linear-probe BAcc by encoder size. (c)~Data (top) and model-size
    (bottom) scaling.}
  \label{fig:results}
\end{figure*}

\paragraph{Implementation and Baselines.}
\label{sec:impl}

We use two CHORD configurations, Base (5.8M parameters) and Large (27.7M),
and pretrain both with masked latent prediction at a 50\% channel--patch masking
ratio; Suppl.~D details their architectures. We compare them with six task-specific models:
EEGNet~\cite{lawhern2018eegnet}, SPaRCNet~\cite{jing2023development},
ContraWR~\cite{yang2023self}, CNN-Transformer~\cite{peh2022transformer},
FFCL~\cite{li2022motor}, and ST-Transformer~\cite{song2021transformer}; and eight
EEG foundation models: BIOT~\cite{yang2023biot}, LaBraM~\cite{jiang2024large},
CBraMod~\cite{wang2025cbramod}, CSBrain~\cite{zhou2025csbrain},
REVE~\cite{ouahidi2025reve}, LUNA~\cite{doner2025luna},
EEGMamba~\cite{wang2025eegmamba}, and LuMamba~\cite{broustail2026lumamba}.
We take baseline results from the original papers only when their
preprocessing and splits match ours, and otherwise fine-tune the released
weights with tuned hyperparameters.
For each foundation-model baseline, the main comparison reports the available
model size with the highest validation macro-average across the 17 datasets.
Suppl.~F describes the baseline evaluation protocol, and
Suppl.~H provides the full downstream results.

\subsection{Main Results}

\paragraph{Fine-Tuned Performance.}

Figure~\ref{fig:results}a reports fine-tuned performance on all 17 datasets
using BAcc (PCC for SEED-VIG), while Table~\ref{tab:main_avg} summarizes the
macro-average.
CHORD-Large achieves the highest macro-average (0.722 versus 0.691 for the
strongest baseline) and significantly outperforms every baseline across the 17
datasets according to Wilcoxon signed-rank tests with Holm correction
($p<0.01$). On both 30-second
sleep-staging tasks, CHORD also outperforms CBraMod, CSBrain, and EEGMamba,
which were pretrained on inputs of the same duration, suggesting an advantage
in modeling temporal context within these 30-second inputs.
CHORD-Base achieves a macro-average of 0.689 with 5.8M parameters, demonstrating a favorable balance between performance and model size.
The gains are smaller on BCIC-IV-2a and BCIC2020-3, which are relatively small
and underrepresented in the pretraining corpus. Of their electrodes, 77\% and
70\% lie outside the 10--20 montage of TUEG, which provides 96\% of pretraining
hours, and the BCIC-IV-2a electrodes outside it appear only in high-density
recordings (1.4\% of hours). Their tasks are also rare: motor imagery accounts
for at most 0.25\% of pretraining hours, and imagined speech is absent. These gaps may
limit the transferable information available for fine-tuning.
Overall, these results show that CHORD transfers effectively across
heterogeneous clinical and BCI tasks despite these differences.

\paragraph{Linear Probing Performance.}

To assess the transferability of the pretrained representations, we freeze each
encoder and train only a linear head on TUEV and P300-Speller
(Figure~\ref{fig:results}b). P300-Speller provides a complementary test of transfer
to a small dataset with a sparse eight-channel montage, as it is absent from the
pretraining corpora of all compared models.
CHORD-Large achieves the highest BAcc on P300-Speller, while CHORD-Base outperforms substantially larger REVE and LUNA
variants.
On TUEV, CHORD-Large remains competitive with REVE-Large despite having
considerably fewer parameters, while CHORD-Base leads among comparably sized
models.
Collectively, these results show that CHORD learns
representations that transfer effectively to both clinical event data and an
out-of-corpus, low-data P300 setting.

\paragraph{Scaling Behavior.}
\label{sec:scaling}

To examine CHORD's scaling behavior, we vary the amount of pretraining
data and the encoder size on TUEV, TUAB, and P300-Speller
(Figure~\ref{fig:results}c).
Both fine-tuning and linear-probe performance improve consistently as the
pretraining corpus and encoder size increase.
The gains from additional pretraining data are most pronounced on
P300-Speller, suggesting that additional pretraining can be particularly
beneficial in this low-data setting with an out-of-corpus montage.
Linear probing improves more rapidly than fine-tuning, narrowing the gap between the
two protocols as scale increases.
These trends suggest that CHORD's performance has not yet reached
saturation within the evaluated range and may continue to benefit from larger
pretraining corpora and greater encoder capacity.

\begin{table}[t]
  \centering
  {\small
  \begin{tabular}{@{}l cc cc@{}}
    \toprule
    \multirow{2}{*}{\textbf{Variant}}
    & \multicolumn{2}{c}{\textbf{TUEV}}
    & \multicolumn{2}{c}{\textbf{TUAB}} \\
    \cmidrule(lr){2-3} \cmidrule(lr){4-5}
     & BAcc$\uparrow$ & W-F1$\uparrow$ & BAcc$\uparrow$ & AUROC$\uparrow$ \\
    \midrule
    \textbf{Full model}
    & $\mathbf{0.680}$
    & $\mathbf{0.821}$
    & $\mathbf{0.817}$
    & $\mathbf{0.889}$ \\
    \midrule
    w/o cross-channel agg.
    & $0.649$
    & $0.760$
    & $0.786$
    & $0.830$ \\
    w/ post-SSM agg.
    & $0.646$
    & $\underline{0.783}$
    & $0.790$
    & $0.851$ \\
    w/ mean-pooling agg.
    & $\underline{0.672}$
    & $0.782$
    & $\underline{0.806}$
    & $0.861$ \\
    \midrule
    Transformer backbone
    & $0.661$
    & $0.768$
    & $0.799$
    & $\underline{0.870}$ \\
    \bottomrule
  \end{tabular}}
  \caption{Ablation of CHORD's core components. Best in \textbf{bold}; second-best \underline{underlined}.}
  \label{tab:ablation}
\end{table}

\subsection{Ablation Study}
\label{sec:ablation}

To assess the contribution of CHORD's core design choices, we ablate the
cross-channel mechanism and backbone of CHORD-Base on TUEV and TUAB
(Table~\ref{tab:ablation}).
\textbf{(i)}~Removing cross-channel aggregation lowers performance on
both TUEV and TUAB, demonstrating the benefit of interaction among recurrent
channel states.
Applying the same CLC after the SSM also lowers performance, indicating
that the gain arises when coupling enters the state dynamics.
Uniform mean pooling recovers
part of the loss from removing aggregation but remains below the input-dependent CLC, indicating that the
adaptive weighting provides an additional benefit over fixed aggregation.
\textbf{(ii)}~Replacing
the selective-SSM backbone with a Transformer that flattens the channel and
time axes into a single sequence~\cite{jiang2024large} also lowers performance
on both datasets. These results
show the effectiveness of combining input-dependent cross-channel coupling with
structured recurrent modeling of spatiotemporal dynamics. \textbf{(iii)}~Among
latent-channel counts $Q\in\{2,4,8,16\}$, $Q{=}4$ performs best on all four
evaluated datasets: $Q{=}2$ degrades performance, whereas a larger $Q$ brings
no consistent gain while enlarging the recurrent state, which grows linearly
with $Q$ (Suppl.~G.3). Additional ablation results are reported in
Suppl.~G.2.

\subsection{Efficiency Analysis}
\label{sec:efficiency}

\begin{figure}[t]
  \centering
  \includegraphics[width=\columnwidth]{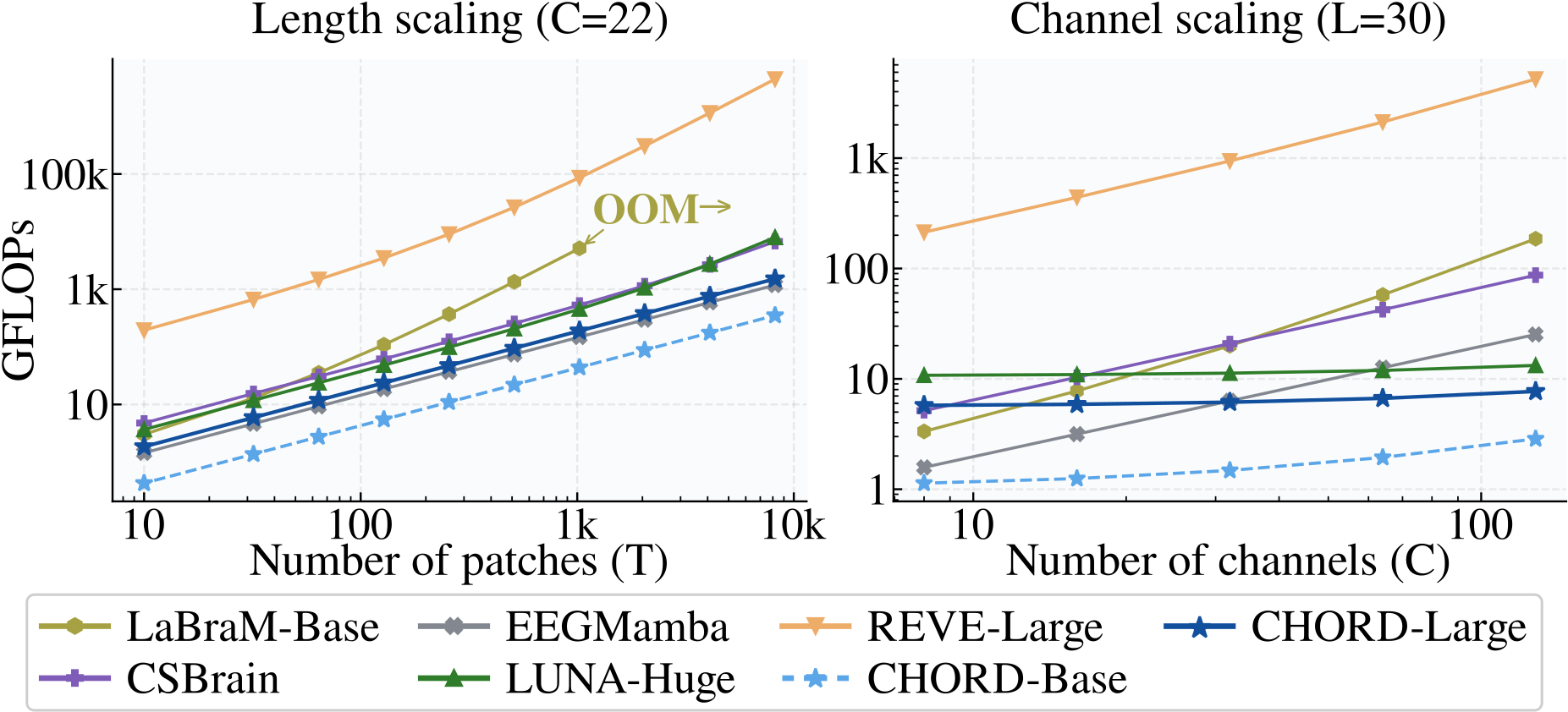}
  \caption{Efficiency comparison with baselines.}
  \label{fig:efficiency_comparison}
\end{figure}

To assess computational scalability, we compare CHORD's encoder floating-point operations (FLOPs) with those
of representative EEG foundation models as sequence length and channel count
increase (Figure~\ref{fig:efficiency_comparison}).
CHORD scales linearly with sequence length, while the channel unification module maps input electrodes to a fixed
latent-channel space, avoiding quadratic growth with the channel count.
Consistent with these properties, CHORD remains among the most efficient models in terms of FLOPs across the sequence lengths and channel counts.
Suppl.~C.1 further characterizes its time and memory
complexity and shows that the parallel scan achieves notably lower latency and
higher throughput than sequential evaluation on long sequences.
These results show that CHORD retains the scalability required for large-scale
EEG pretraining despite recurrent cross-channel coupling.

\subsection{Representation Analysis}
\label{sec:repr}

\begin{figure}[t]
  \centering
  \includegraphics[width=0.94\columnwidth]{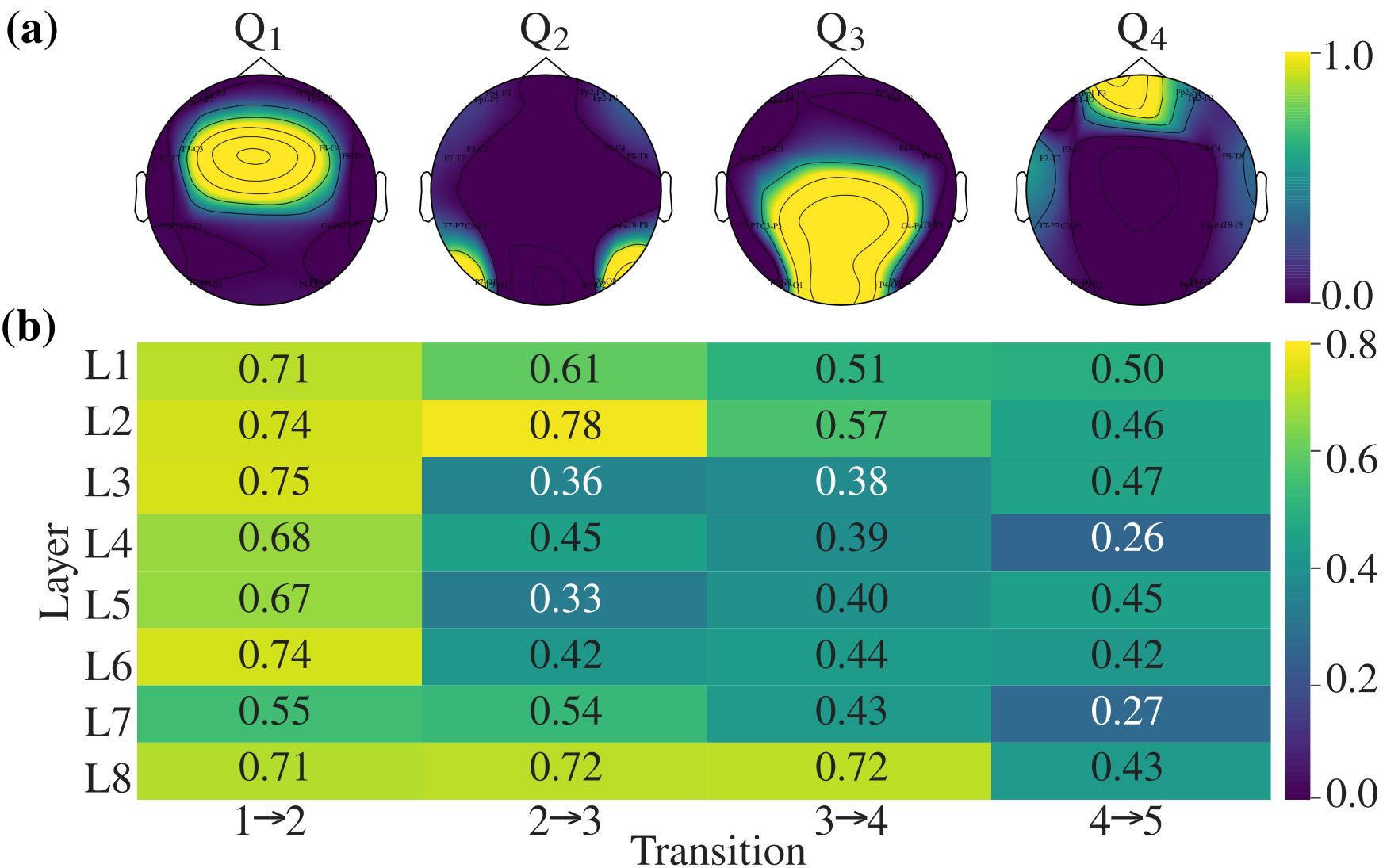}
  \caption{Latent-channel specialization and dynamic aggregation on TUEV.
    \textbf{(a)}~Unification-query attention.
    \textbf{(b)}~Temporal variation in CLC aggregation weights across layers.}
  \label{fig:gating}
\end{figure}

Figure~\ref{fig:gating} characterizes the spatial organization induced by the channel unification module and the temporal variation in CLC's channel weights.
The electrode-wise attention maps in Figure~\ref{fig:gating}a show that the four unification queries attend to distinct spatial regions, forming a compact latent representation of the input montage.
Figure~\ref{fig:gating}b quantifies changes in the CLC aggregation weights at each layer using the total-variation distance between consecutive weight distributions.
The consistently pronounced first transition ($1{\rightarrow}2$) corresponds
to the shift from the initial weights, which are uniform by construction, to
input-dependent routing.
Excluding this initialization transition, the weight distributions remain
time-varying (mean distance $0.472$), showing that the learned weights are not
fixed over time. They also depend on the input: the class-conditional weight
distributions differ significantly under a recording-level permutation test,
and the first-layer weights of epileptiform windows diverge from those of
background windows at the event patch (Suppl.~G.5).
The mean-pooling ablation provides complementary evidence for adaptive
aggregation: replacing the state-dependent weights with a uniform average
reduces downstream performance (Table~\ref{tab:ablation}). Overall, these
results indicate that CHORD organizes heterogeneous electrodes into spatially
differentiated latent channels and adjusts their contributions to the shared
cross-channel context over time.

\section{Conclusion}
\label{sec:conclusion}

We presented CHORD, an EEG foundation model that integrates cross-channel
interactions into a selective state-space encoder. CLC coordinates latent-channel
states through a dynamically weighted shared
core while preserving channel-specific temporal dynamics. The resulting DPLR
Jacobian keeps each Newton step tractable and supports efficient time-parallel
evaluation. Across 13 downstream tasks and 17 public datasets, CHORD achieved the
highest macro-average performance, with state-of-the-art results on most datasets.
Linear-probe and ablation results further support the transferability of the learned
representations and the benefit of adaptive cross-channel coupling, while the scaling
trends indicate potential with additional data and model capacity.
We hope that CHORD will provide a basis for broader advances in EEG foundation
modeling, including extensions of its recurrent formulation toward streaming EEG
analysis and real-time BCI applications that require modeling temporal and
cross-channel dynamics.

\section*{Acknowledgments}
This work was supported by the Institute of Information \& Communications Technology Planning \& Evaluation (IITP) grant funded by the Korea government (MSIT) (No.~\mbox{RS-2019-II190079}, Artificial Intelligence Graduate School Program (Korea University)), the National Research Foundation of Korea (NRF) grant funded by the Korea government (MSIT) (No.~\mbox{RS-2026-25518987}, K-NeuroMind NEXUS: Neurocognitive-Affective Next-Generation Cross-modal Foundation Platform), and the IITP grant funded by the Korea government (MSIT) (No.~\mbox{RS-2026-25507543}, Development of AI Co-Scientist based on Scientific Causal World Model).

\bibliography{refs}

\clearpage
\onecolumn
\appendix
\setcounter{secnumdepth}{2}
\makeatletter
\let\addcontentsline\chord@addcontentsline
\makeatother
\setcounter{tocdepth}{2}
\begin{center}
  {\Large\bfseries Supplementary Material}
\end{center}
\bigskip
\makeatletter
\@starttoc{toc}
\makeatother
\twocolumn

\setcounter{secnumdepth}{2}
\renewcommand{\thesection}{\Alph{section}}
\renewcommand{\thesubsection}{\Alph{section}.\arabic{subsection}}

\section{Related Work}
\label{app:related}

\subsection{Task-Specific EEG Models}

Task-specific EEG models have introduced architectures tailored to the
temporal and spatial characteristics of particular EEG applications. EEGNet~\cite{lawhern2018eegnet} uses
depthwise and separable convolutions to learn temporal and spatial filters within
a compact architecture, while SPaRCNet~\cite{jing2023development} employs densely
connected convolutional blocks for clinical EEG classification.
Other approaches combine task-oriented objectives with hybrid architectures.
ContraWR~\cite{yang2023self} learns representations for sleep staging by contrasting each segment
against dataset-level statistics, and CNN-Transformer~\cite{peh2022transformer} combines
local convolutional features with Transformer-based context modeling for EEG
artifact detection. For BCI applications, FFCL~\cite{li2022motor} fuses
parallel convolutional and recurrent features for motor imagery
classification, whereas ST-Transformer~\cite{song2021transformer} models spatial and
temporal dependencies through attention for emotion recognition.
State Mamba~\cite{weng2026statemamba} combines spatial and temporal state
transitions with self-supervised alignment objectives for cross-subject emotion
and sleep decoding.
These methods provide diverse task-specific inductive biases, but were primarily
developed and validated within particular application settings rather than
pretrained as shared encoders across heterogeneous clinical and BCI tasks.

\subsection{EEG Foundation Models}

EEG foundation models instead learn transferable representations through
self-supervised pretraining across large EEG corpora. BIOT~\cite{yang2023biot} tokenizes channel-wise
signal segments into a common sequence for learning across heterogeneous biosignal
datasets, while LaBraM~\cite{jiang2024large} predicts masked neural codes over EEG
channel patches. Subsequent models incorporate more explicit
spatiotemporal structure. CBraMod~\cite{wang2025cbramod} separates spatial and temporal dependencies using
criss-cross attention, and CSBrain~\cite{zhou2025csbrain} combines cross-scale
spatiotemporal tokens with structured sparse attention.

Electrode-layout variability has further motivated setup-adaptive
representations. REVE~\cite{ouahidi2025reve} jointly encodes electrode coordinates and temporal positions
through four-dimensional positional encoding, whereas LUNA~\cite{doner2025luna}
maps arbitrary electrode layouts to a fixed latent space using
coordinate-conditioned queries and cross-attention.
State-space backbones provide another direction for scalable EEG representation
learning. FEMBA~\cite{tegon2025femba} combines a two-dimensional channel--time
tokenizer with bidirectional Mamba blocks, emphasizing efficient pretraining on
large-scale clinical EEG. EEGMamba~\cite{wang2025eegmamba} integrates temporal and
spectral patch representations before flattening channel and time patches into a
single sequence for bidirectional Mamba encoding. LuMamba~\cite{broustail2026lumamba}
instead combines latent channel unification with bidirectional state-space modeling.

\section{Method Derivations and Algorithms}
\label{app:deriv}

This section derives the ZOH discretization of CHORD-SSM, the Newton
linearization and DPLR structure of the CLC transition Jacobian, and the
structure-aware parallel scan. Algorithms~\ref{alg:chord_forward}--\ref{alg:newton_scan}
then summarize the resulting CHORD-Mamba forward pass, CLC-coupled state
transition, and Newton scan.

\subsection{Discretization of CHORD-SSM}
\label{app:disc}

For latent channel $q$ at patch $t$, let $\Delta_{q,t}$ denote the
selective step size and $\tau\in[0,\Delta_{q,t}]$ local continuous time within
the corresponding sampling interval, with
$\mathbf{h}_{q}(0)=\mathbf{h}_{q,t-1}$ and
$\mathbf{h}_{q}(\Delta_{q,t})=\mathbf{h}_{q,t}$. Under ZOH, the selective input
drive and the CLC injection are held constant over this interval, giving
\begin{equation}
  \frac{\mathrm{d}\mathbf{h}_{q}(\tau)}
       {\mathrm{d}\tau}
    = \mathbf{A}_{q}\mathbf{h}_{q}(\tau)
    + \mathbf{B}_{q,t}\mathbf{x}_{q,t}
    + \boldsymbol{\Psi}_{t}.
  \label{eq:disc_cont}
\end{equation}
Applying variation of constants to Eq.~\eqref{eq:disc_cont} yields
\begin{equation}
  \begin{aligned}
    \mathbf{h}_{q,t}
      ={}& e^{\Delta_{q,t}\mathbf{A}_q}\mathbf{h}_{q,t-1} \\
      &+ \int_{0}^{\Delta_{q,t}}
      e^{(\Delta_{q,t}-\tau)\mathbf{A}_q}
      \bigl(\mathbf{B}_{q,t}\mathbf{x}_{q,t}
      +\boldsymbol{\Psi}_{t}\bigr)\,\mathrm{d}\tau .
  \end{aligned}
  \label{eq:voc}
\end{equation}
The input drive and coupling can therefore be factored out. Substituting
$s=\Delta_{q,t}-\tau$ gives
\begin{equation}
  \begin{aligned}
  \mathbf{h}_{q,t}
  &= e^{\Delta_{q,t}\mathbf{A}_q}\mathbf{h}_{q,t-1}\\
  &\quad+ \left(\int_{0}^{\Delta_{q,t}}e^{s\mathbf{A}_q}\,
    \mathrm{d}s\right)
    \bigl(\mathbf{B}_{q,t}\mathbf{x}_{q,t}
    +\boldsymbol{\Psi}_{t}\bigr).
  \end{aligned}
  \label{eq:disc_integral}
\end{equation}
Evaluating the matrix integral,
\begin{equation}
  \int_{0}^{\Delta_{q,t}}e^{s\mathbf{A}_q}\,\mathrm{d}s
  =(\Delta_{q,t}\mathbf{A}_q)^{-1}
  \bigl(e^{\Delta_{q,t}\mathbf{A}_q}-\mathbf{I}\bigr)\Delta_{q,t},
  \label{eq:disc_matrix_integral}
\end{equation}
yields
\begin{equation}
  \mathbf{h}_{q,t}
  = \bar{\mathbf{A}}_{q,t}\mathbf{h}_{q,t-1}
  + \bar{\mathbf{B}}_{q,t}\mathbf{x}_{q,t}
  + \bar{\boldsymbol{\Psi}}_{q,t},
  \label{eq:disc_update}
\end{equation}
with the discretized maps
\begin{equation}
  \begin{gathered}
    \bar{\mathbf{A}}_{q,t}
      = e^{\Delta_{q,t}\mathbf{A}_q}, \\
    \bar{\mathbf{B}}_{q,t}
      = (\Delta_{q,t}\mathbf{A}_q)^{-1}
        \bigl(\bar{\mathbf{A}}_{q,t}-\mathbf{I}\bigr)
        \Delta_{q,t}\mathbf{B}_{q,t}, \\
    \bar{\boldsymbol{\Psi}}_{q,t}
      = (\Delta_{q,t}\mathbf{A}_q)^{-1}
        \bigl(\bar{\mathbf{A}}_{q,t}-\mathbf{I}\bigr)
        \Delta_{q,t}\boldsymbol{\Psi}_{t}.
  \end{gathered}
  \label{eq:disc_maps}
\end{equation}
We use a diagonal transition initialized as
$\mathbf{A}_q=-\operatorname{diag}(1,\ldots,N)$, following
S4D-Real~\cite{gu2022diagonal}; consequently,
$\bar{\mathbf{A}}_{q,t}$ is also diagonal.
Equations~\eqref{eq:disc_update} and~\eqref{eq:disc_maps} recover the
recurrence in Eqs.~\eqref{eq:clumamba_disc}
and~\eqref{eq:clumamba_maps}. Although $\boldsymbol{\Psi}_{t}$ is shared across
channels, the integral operator depends on $\mathbf{A}_q$ and
$\Delta_{q,t}$, so the resulting injection
$\bar{\boldsymbol{\Psi}}_{q,t}$ varies across channels.

\paragraph{Implementation Note.}
Following the exponential--Euler discretization formalized by
\citet{lahoti2026mamba3} for the released Mamba-1~\cite{gu2023mamba} and
Mamba-2~\cite{dao2024transformers} implementations, our implementation exponentiates
the homogeneous transition while approximating the input integral using the
right-endpoint Euler rule. We apply the same rule to the CLC coupling integral.
Specifically, the exact ZOH drive maps in Eq.~\eqref{eq:disc_maps} are
approximated in the implementation as
\begin{equation}
  \bar{\mathbf{B}}^{\mathrm{E}}_{q,t}
    :=\Delta_{q,t}\mathbf{B}_{q,t},
  \qquad
  \bar{\boldsymbol{\Psi}}^{\mathrm{E}}_{q,t}
    :=\Delta_{q,t}\boldsymbol{\Psi}_{t}.
  \label{eq:impl_disc_maps}
\end{equation}
The exact ZOH drive operator admits the expansion
\begin{equation}
  \begin{aligned}
    &(\Delta_{q,t}\mathbf{A}_q)^{-1}
      \bigl(e^{\Delta_{q,t}\mathbf{A}_q}-\mathbf{I}\bigr)
      \Delta_{q,t} \\
    &\qquad= \Delta_{q,t}\mathbf{I}
      + \frac{\Delta_{q,t}^{2}}{2}\mathbf{A}_q
      + O(\Delta_{q,t}^{3}).
  \end{aligned}
  \label{eq:zoh_drive_expansion}
\end{equation}
Thus, replacing this operator by $\Delta_{q,t}\mathbf{I}$ yields a
first-order exponential--Euler approximation, with per-step error
$O(\Delta_{q,t}^{2})$, for both the input and CLC drives.
The resulting implemented state update is
\begin{equation}
  \mathbf{h}_{q,t}
  = \bar{\mathbf{A}}_{q,t}\mathbf{h}_{q,t-1}
  + \bar{\mathbf{B}}^{\mathrm{E}}_{q,t}\mathbf{x}_{q,t}
  + \bar{\boldsymbol{\Psi}}^{\mathrm{E}}_{q,t}.
  \label{eq:impl_disc_update}
\end{equation}
For the exact-ZOH formulation in Eq.~\eqref{eq:disc_update}, the
exponential--Euler maps in Eq.~\eqref{eq:impl_disc_maps} are replaced by their
exact counterparts in
Eq.~\eqref{eq:disc_maps}; this substitution leaves the DPLR structure and rank
bound unchanged.
In what follows, we use the implemented recurrence in
Eq.~\eqref{eq:impl_disc_update} to derive the Jacobian and algorithms, including
the representation-aware DPLR composition used to evaluate Newton corrections
in the released implementation.

\subsection{Newton Linearization and DPLR Transition-Jacobian Structure}
\label{app:woodbury}

\paragraph{Newton System for the Coupled Recurrence.}

Stacking the channel states and inputs yields the CLC-coupled recurrence
$\mathbf{H}_t=f_{\theta}(\mathbf{H}_{t-1},\mathbf{X}_t)$, where $f_\theta$
denotes the CLC-coupled recurrent transition,
$\mathbf{H}_t=[\mathbf{h}_{1,t};\ldots;\mathbf{h}_{Q,t}]$, and
$\mathbf{X}_t=[\mathbf{x}_{1,t};\ldots;\mathbf{x}_{Q,t}]$. Extending this
representation over time gives the state trajectory
$\mathbf{H}_{1:T}=[\mathbf{H}_1;\ldots;\mathbf{H}_T]$ and input sequence
$\mathbf{X}_{1:T}=[\mathbf{X}_1;\ldots;\mathbf{X}_T]$.
We measure the trajectory's consistency with the coupled recurrence at time
step $t$ by the residual~\cite{danieli2025pararnn}
\begin{equation}
  \mathcal{F}_t(\mathbf{H}_{1:T})
    =\mathbf{H}_t-f_{\theta}(\mathbf{H}_{t-1},\mathbf{X}_t).
  \label{eq:app_step_residual}
\end{equation}
Stacking the stepwise residuals gives
\begin{equation}
  \mathcal{F}(\mathbf{H}_{1:T})
    =[\mathcal{F}_1;\ldots;\mathcal{F}_T].
  \label{eq:app_trajectory_residual}
\end{equation}
We approximate the recurrent trajectory using $K$ Newton
iterations~\cite{ortega2000iterative} applied to the system
$\mathcal{F}(\mathbf{H}_{1:T})=\mathbf{0}$. At Newton iteration $k$,
linearizing around the current trajectory $\mathbf{H}^{(k)}_{1:T}$ gives the
correction $\delta\mathbf{H}^{(k)}_{1:T}$ by solving
\begin{equation}
  \mathbf{J}_{\mathcal F}(\mathbf{H}^{(k)}_{1:T})
  \,\delta\mathbf{H}^{(k)}_{1:T}
  =-\mathcal{F}(\mathbf{H}^{(k)}_{1:T}),
  \label{eq:app_newton_system}
\end{equation}
where $\mathbf{J}_{\mathcal F}$ is the Jacobian of
$\mathcal{F}(\mathbf{H}_{1:T})$ with respect to $\mathbf{H}_{1:T}$.
Because each $\mathcal{F}_t$ depends only on
$\mathbf{H}_{t-1}$ and $\mathbf{H}_t$, this Jacobian is block-bidiagonal, and
the system expands to
\begin{equation}
  \begin{bmatrix}
    \mathbf{I} & & & \\
    -\mathbf{J}^{(k)}_2 & \mathbf{I} & & \\
    & \ddots & \ddots & \\
    & & -\mathbf{J}^{(k)}_T & \mathbf{I}
  \end{bmatrix}
  \delta\mathbf{H}^{(k)}_{1:T}
  =
  \begin{bmatrix}
    \mathbf{r}^{(k)}_1\\
    \mathbf{r}^{(k)}_2\\
    \vdots\\
    \mathbf{r}^{(k)}_T
  \end{bmatrix},
  \label{eq:app_newton_block_system}
\end{equation}
where the residual and transition Jacobian are
\begin{equation}
  \begin{gathered}
    \mathbf{r}^{(k)}_t
      =-\mathcal{F}_t(\mathbf{H}^{(k)}_{1:T})
      =f_{\theta}(\mathbf{H}^{(k)}_{t-1},\mathbf{X}_t)
        -\mathbf{H}^{(k)}_t,\\
    \mathbf{J}^{(k)}_t
      =\left.
       \frac{\partial f_{\theta}(\mathbf{H}_{t-1},\mathbf{X}_t)}
            {\partial\mathbf{H}_{t-1}}
       \right|_{\mathbf{H}_{t-1}=\mathbf{H}^{(k)}_{t-1}} .
  \end{gathered}
  \label{eq:app_newton_terms}
\end{equation}
With $\delta\mathbf{H}^{(k)}_0=\mathbf{0}$, its $t$-th block row gives
\begin{equation}
    \delta\mathbf{H}^{(k)}_t
      =\mathbf{J}^{(k)}_t\delta\mathbf{H}^{(k)}_{t-1}
        +\mathbf{r}^{(k)}_t.
  \label{eq:app_newton_recurrence}
\end{equation}

\paragraph{Transition-Jacobian Decomposition.}
The input $\mathbf{X}_t$ and the selective quantities generated from it are
treated as constants. All Jacobian factors below are evaluated at the current
iterate $\mathbf{H}^{(k)}_{t-1}$; we suppress the iteration superscript for
readability. The block
$(\mathbf{J}_t)_{ij}:=\partial\mathbf{h}_{i,t}/
\partial\mathbf{h}_{j,t-1}$ measures how the previous state of source channel
$j$ affects the state of target channel $i$, and is
\begin{equation}
  (\mathbf{J}_t)_{ij}
  =
  \underbrace{\delta_{ij}\bar{\mathbf{A}}_{i,t}}
    _{\text{local transition}}
  +
  \overbrace{
    \underbrace{
      \frac{\partial\bar{\boldsymbol{\Psi}}^{\mathrm{E}}_{i,t}}
           {\partial\bar{\mathbf{h}}_{t-1}}}
      _{\text{(i)}}
    \underbrace{
      \frac{\partial\bar{\mathbf{h}}_{t-1}}
           {\partial\mathbf{h}_{j,t-1}}}
      _{\text{(ii)}}}
    ^{\text{cross-channel coupling}} .
  \label{eq:transition_jacobian_block}
\end{equation}

\paragraph{Coupling-Path Derivatives.}

The cross-channel coupling term in
Eq.~\eqref{eq:transition_jacobian_block} decomposes into the following target-
and source-side derivatives.

\textit{(i) Discretized-coupling derivative.} The exponential--Euler
coupling gives
\begin{equation}
  \mathbf{U}_{i,t}
  :=\frac{\partial\bar{\boldsymbol{\Psi}}^{\mathrm{E}}_{i,t}}
       {\partial\bar{\mathbf{h}}_{t-1}}
  =
  \Delta_{i,t}
  \frac{\partial\boldsymbol{\Psi}_t}
       {\partial\bar{\mathbf{h}}_{t-1}}.
  \label{eq:disc_coupling_jacobian}
\end{equation}
\textit{(ii) Shared-core derivative.} For source channel $j$,
\begin{equation}
  \begin{aligned}
    (\mathbf{V}_{j,t})^\top
      &:= \frac{\partial\bar{\mathbf{h}}_{t-1}}
      {\partial\mathbf{h}_{j,t-1}} \\
      &= \frac{\partial}{\partial\mathbf{h}_{j,t-1}}
        \left(\sum_{\ell}\alpha_{\ell,t}\mathbf{h}_{\ell,t-1}\right) \\
      &= \alpha_{j,t}\mathbf{I}_N
       + \sum_{\ell} \mathbf{h}_{\ell,t-1}
         \frac{\partial\alpha_{\ell,t}}{\partial e_{j,t}}
         \frac{\partial e_{j,t}}
              {\partial\mathbf{h}_{j,t-1}} \\
      &= \alpha_{j,t}\mathbf{I}_N
       + \sum_{\ell} \alpha_{\ell,t}(\delta_{\ell j}-\alpha_{j,t})
         \mathbf{h}_{\ell,t-1}\mathbf{w}^\top \\
      &= \alpha_{j,t}\mathbf{I}_N
       + \alpha_{j,t}\bigl(\mathbf{h}_{j,t-1}
         -\bar{\mathbf{h}}_{t-1}\bigr)\mathbf{w}^\top .
  \end{aligned}
  \label{eq:core_jac}
\end{equation}
Here, $\delta_{ab}$ denotes the Kronecker delta. In
Eq.~\eqref{eq:core_jac}, $\alpha_{j,t}\mathbf{I}_N$ is the direct contribution
of source channel $j$, whereas
$\alpha_{j,t}(\mathbf{h}_{j,t-1}-\bar{\mathbf{h}}_{t-1})\mathbf{w}^\top$
arises from differentiating its state-dependent aggregation weight. Thus,
factor~(ii) includes both the direct state path and the change in channel
weighting.

Combining the two factors gives the explicit target--source block
\begin{equation}
  (\mathbf{J}_t)_{ij}
  =\delta_{ij}\bar{\mathbf{A}}_{i,t}
  +\mathbf{U}_{i,t}(\mathbf{V}_{j,t})^\top .
  \label{eq:explicit_dplr_block}
\end{equation}

\paragraph{DPLR Factorization and Rank Bound.}

Equation~\eqref{eq:explicit_dplr_block} applies to every
target--source channel pair $(i,j)$. The full transition Jacobian therefore has
the DPLR form
\begin{equation}
  \begin{aligned}
    \mathbf{J}_t
      &=\mathbf{D}_t+\mathbf{U}_t\mathbf{V}_t^\top,
      \qquad \text{where}\\
    \mathbf{D}_t
      &=\operatorname{blockdiag}
        (\bar{\mathbf{A}}_{1,t},\ldots,\bar{\mathbf{A}}_{Q,t}),\\
    \mathbf{U}_t
      &=\left[\mathbf{U}_{i,t}\right]_{i=1}^{Q}
        \in\mathbb{R}^{QN\times N},\\
    \mathbf{V}_t^\top
      &=\left[(\mathbf{V}_{1,t})^\top,\ldots,
                    (\mathbf{V}_{Q,t})^\top\right]
        \in\mathbb{R}^{N\times QN}.
  \end{aligned}
  \label{eq:app_dplr_jacobian}
\end{equation}
This has the same DPLR form and dimensions as the ZOH factorization in
Eqs.~\eqref{eq:dplr_jacobian} and~\eqref{eq:dplr_factors}.

Because $\mathbf{U}_t$ has $N$ columns and $\mathbf{V}_t^\top$ has $N$
rows, the low-rank term satisfies
\begin{equation}
  \operatorname{rank}
  (\mathbf{U}_t\mathbf{V}_t^\top)
  \leq N,
  \label{eq:app_rank_bound}
\end{equation}
independently of $Q$. In the Newton recurrence of
Eq.~\eqref{eq:app_newton_recurrence}, the DPLR factorization evaluates the
Jacobian action as
\begin{equation}
  \mathbf{J}_t\delta\mathbf{H}_{t-1}
  =\mathbf{D}_t\delta\mathbf{H}_{t-1}
  +\mathbf{U}_t(\mathbf{V}_t^\top\delta\mathbf{H}_{t-1}).
  \label{eq:structured_jvp}
\end{equation}
Since $\mathbf{D}_t$ is diagonal and the intermediate vector
$\mathbf{V}_t^\top\delta\mathbf{H}_{t-1}$ is $N$-dimensional, this operation
costs $O(QN^2)$ without materializing a dense $QN\times QN$ Jacobian. The next
section extends this structured computation to parallel composition over time.

\subsection{Structure-Aware Parallel Scan}

To evaluate the Newton-linearized recurrence in parallel over time, we
associate each correction update with the affine operator
$\mathcal{O}^{(k)}_t=(\mathbf{J}^{(k)}_t,\mathbf{r}^{(k)}_t)$, which maps
$\delta\mathbf{H}^{(k)}_{t-1}$ to $\delta\mathbf{H}^{(k)}_t$.
Since affine-operator composition is associative, a binary prefix
scan~\cite{ladner1980parallel} composes
$\{\mathcal{O}^{(k)}_t\}_{t=1}^{T}$ pairwise along a tree whose number of nodes
halves at each level. The matrix component of each per-step operator is
$\mathbf{J}^{(k)}_t$, which is DPLR by
Eq.~\eqref{eq:app_dplr_jacobian}. When two adjacent scan operators are
composed, their matrix components multiply. For two DPLR components, this
product is
\begin{equation}
\begin{gathered}
(\mathbf{D}_2+\mathbf{U}_2\mathbf{V}_2^\top)
(\mathbf{D}_1+\mathbf{U}_1\mathbf{V}_1^\top)
\;=\;\mathbf{D}_2\mathbf{D}_1+\widetilde{\mathbf{U}}
\widetilde{\mathbf{V}}^\top,\\[-2pt]
\widetilde{\mathbf{U}}
\;=\;[\mathbf{D}_2\mathbf{U}_1,\mathbf{U}_2],\\[-2pt]
\widetilde{\mathbf{V}}^\top
\;=\;\begin{bmatrix}
\mathbf{V}_1^\top\\
\mathbf{V}_2^\top\mathbf{D}_1+
(\mathbf{V}_2^\top\mathbf{U}_1)\mathbf{V}_1^\top
\end{bmatrix}.
\end{gathered}
\label{eq:dplr_composition}
\end{equation}
Since $\mathbf{D}_2\mathbf{D}_1$ remains diagonal, composing corrections of
ranks $r_1$ and $r_2$ yields a DPLR correction of rank at most $r_1+r_2$.
As pairwise composition proceeds up the tree, the accumulated correction
rank grows and can eventually reach $QN$. The scan therefore carries the DPLR
factors through the lower levels, where most nodes reside, and switches
rank-saturated intermediates to the more efficient dense representation only at
higher levels, where fewer nodes remain. Consequently, the resulting scan
remains exact without additional approximation while avoiding dense
computation over the widest levels of the tree.

\begin{algorithm}[tb]
\caption{CHORD-Mamba Forward Pass}
\label{alg:chord_forward}
\begin{algorithmic}[1]
\REQUIRE Latent-channel tokens $\hat{\mathbf{E}}$, learned parameters $\theta$,
  and number of Newton iterations $K$
\ENSURE CHORD-Mamba output $\tilde{\mathbf{E}}$
\STATE $(\mathbf{x},\mathbf{z})\gets
  \operatorname{InputBranches}(\operatorname{Norm}(\hat{\mathbf{E}}))$
\FORALL{$q=1,\ldots,Q$ and $t=1,\ldots,T$ \textbf{ in parallel}}
  \STATE $\Delta_{q,t}\gets
    \operatorname{softplus}(f_{\Delta,q}(\mathbf{x}_{q,t})+\epsilon_q)$
  \STATE $(\mathbf{B}_{q,t},\mathbf{C}_{q,t})\gets
    (f_B(\mathbf{x}_{q,t}),f_C(\mathbf{x}_{q,t}))$
  \STATE $\bar{\mathbf{A}}_{q,t}\gets e^{\Delta_{q,t}\mathbf{A}_q}$
  \STATE $\bar{\mathbf{B}}^{\mathrm{E}}_{q,t}\gets
    \Delta_{q,t}\mathbf{B}_{q,t}$
\ENDFOR
\STATE $\mathbf{H}^{(0)}_{1:T}\gets
  \operatorname{Initialize}(\mathbf{X}_{1:T})$ using the uncoupled recurrence
\STATE $\mathbf{H}_{1:T}\gets
  \operatorname{StructuredNewtonScan}
  (f_\theta,\mathbf{X}_{1:T},
   \mathbf{H}^{(0)}_{1:T},K)$
\FORALL{$q=1,\ldots,Q$ and $t=1,\ldots,T$ \textbf{ in parallel}}
  \STATE $\mathbf{y}_{q,t}\gets
    \mathbf{C}_{q,t}\mathbf{h}_{q,t}+d_q\mathbf{x}_{q,t}$
\ENDFOR
\STATE $\tilde{\mathbf{E}}\gets
  \operatorname{OutputProjection}(\mathbf{y}\odot\mathbf{z})$
\STATE \textbf{return} $\tilde{\mathbf{E}}$
\end{algorithmic}
\end{algorithm}

\begin{algorithm}[tb]
\caption{CLC-Coupled CHORD-SSM State Transition}
\label{alg:clc_transition}
\begin{algorithmic}[1]
\REQUIRE Stacked state $\mathbf{H}_{t-1}$, input $\mathbf{X}_t$, learned
  parameters $\theta$, and precomputed
  $\{\Delta_{q,t},\bar{\mathbf{A}}_{q,t},
  \bar{\mathbf{B}}^{\mathrm{E}}_{q,t}\}_{q=1}^{Q}$
\ENSURE Updated state $\mathbf{H}_t
  =f_\theta(\mathbf{H}_{t-1},\mathbf{X}_t)$
\FORALL{$q=1,\ldots,Q$ \textbf{ in parallel}}
  \STATE $e_{q,t}\gets\mathbf{w}^{\top}\mathbf{h}_{q,t-1}$
\ENDFOR
\STATE $\boldsymbol{\alpha}_t\gets
  \operatorname{softmax}(e_{1,t},\ldots,e_{Q,t})$
\STATE $\bar{\mathbf{h}}_{t-1}\gets
  \sum_{q=1}^{Q}\alpha_{q,t}\mathbf{h}_{q,t-1}$
\STATE $\boldsymbol{\Psi}_t\gets
  \tanh\!\bigl(\operatorname{GLU}(
  \mathbf{W}_g\operatorname{Norm}(\bar{\mathbf{h}}_{t-1})+\mathbf{b}_g)\bigr)$
\FORALL{$q=1,\ldots,Q$ \textbf{ in parallel}}
  \STATE $\bar{\boldsymbol{\Psi}}^{\mathrm{E}}_{q,t}\gets
    \Delta_{q,t}\boldsymbol{\Psi}_t$
  \STATE $\mathbf{h}_{q,t}\gets
    \bar{\mathbf{A}}_{q,t}\mathbf{h}_{q,t-1}
    +\bar{\mathbf{B}}^{\mathrm{E}}_{q,t}\mathbf{x}_{q,t}
    +\bar{\boldsymbol{\Psi}}^{\mathrm{E}}_{q,t}$
\ENDFOR
\STATE $\mathbf{H}_t\gets
  [\mathbf{h}_{1,t};\ldots;\mathbf{h}_{Q,t}]$
\STATE \textbf{return} $\mathbf{H}_t$
\end{algorithmic}
\end{algorithm}

\begin{algorithm}[tb]
\caption{Structure-Aware Newton Scan}
\label{alg:newton_scan}
\begin{algorithmic}[1]
\REQUIRE Transition $f_\theta$, input trajectory $\mathbf{X}_{1:T}$,
  initial iterate $\mathbf{H}^{(0)}_{1:T}$, and Newton iteration count $K$
\ENSURE Coupled state trajectory $\mathbf{H}^{(K)}_{1:T}$
\FOR{$k=0,\ldots,K-1$}
  \STATE $\mathbf{H}^{(k)}_0
    =\delta\mathbf{H}^{(k)}_0\gets\mathbf{0}$
  \FORALL{$t=1,\ldots,T$ \textbf{ in parallel}}
    \STATE $\mathbf{r}^{(k)}_t\gets
      f_{\theta}(\mathbf{H}^{(k)}_{t-1},\mathbf{X}_t)
      -\mathbf{H}^{(k)}_t$
    \STATE $\mathbf{J}^{(k)}_t
      =\mathbf{D}^{(k)}_t+
       \mathbf{U}^{(k)}_t(\mathbf{V}^{(k)}_t)^\top$
    \STATE $\mathcal{O}^{(k)}_t
      \gets(\mathbf{J}^{(k)}_t,\mathbf{r}^{(k)}_t)$
  \ENDFOR
  \STATE $\delta\mathbf{H}^{(k)}_{1:T}\gets
    \operatorname{BinaryPrefixScan}
    (\{\mathcal{O}^{(k)}_t\}_{t=1}^{T},
    \delta\mathbf{H}^{(k)}_0)$
  \FORALL{$t=1,\ldots,T$ \textbf{ in parallel}}
    \STATE $\mathbf{H}^{(k+1)}_t\gets
      \mathbf{H}^{(k)}_t+\delta\mathbf{H}^{(k)}_t$
  \ENDFOR
\ENDFOR
\STATE \textbf{return} $\mathbf{H}^{(K)}_{1:T}$
\end{algorithmic}
\end{algorithm}

\section{Computational Analysis}
\label{app:computational}

\begin{table*}[t]
  \centering
  {\small\setlength{\tabcolsep}{6pt}
  \begin{tabular}{lcc}
    \toprule
    \textbf{Model} & \textbf{Computational Complexity} & \textbf{Memory Complexity} \\
    \midrule
    Mamba (channel-independent) & $O(CDNT)$ & $O(CDNT)$ \\
    LaBraM (full self-attention) & $O(C^2DT^2)$ & $O(C^2T^2)$ \\
    LUNA (latent-space attention) & $O(QDT^2)$ & $O(QT^2)$ \\
    CBraMod                      & $O(C^2DT + CDT^2)$ & $O(C^2T + CT^2)$ \\
    \midrule
    CHORD (dense-transition scan) & $O(QDNT + Q^3N^3T)$ & $O(Q^2N^2T)$ \\
    \textbf{CHORD (structured scan)} & $O(QDNT + Q^2N^3T)$ & $O(QN^2T)$ \\
    \bottomrule
  \end{tabular}}
  \caption{Dominant per-layer computational and memory complexity.}
  \label{tab:complexity}
\end{table*}

\subsection{Complexity and Parallel-Evaluation Efficiency}
\label{app:efficiency}

\paragraph{Structured-Scan Complexity.}
Following the standard binary prefix-scan construction~\cite{ladner1980parallel}
within the Newton-linearized framework of ParaRNN~\cite{danieli2025pararnn},
CHORD admits two scan realizations that evaluate the same linearized recurrence
but differ in how intermediate transition products are represented, corresponding
to the two rows in Table~\ref{tab:complexity}. A dense-transition scan materializes
every such product as a dense $QN\times QN$ matrix, requiring $O(Q^3N^3T)$
computation and $O(Q^2N^2T)$ memory. Our structured scan instead carries the
per-step diagonal and low-rank factors through the lower levels of the composition
tree, where most nodes reside. As correction ranks add under composition, each
intermediate remains factored until its rank reaches $QN$ and is represented
densely only at the upper levels, where geometrically fewer nodes remain. This
representation-aware composition evaluates each linearized recurrence without
additional approximation while avoiding dense computation over the widest
levels of the tree, yielding
$O(Q^2N^3T)$ computation, $O(QN^2T)$ memory under level-wise execution,
and $O(\log T)$ parallel depth.
During training, we implicitly differentiate the resulting recurrent trajectory
and solve the corresponding adjoint recurrence in parallel, without unrolling the
Newton iterations.

\paragraph{Comparison with Channel-Aware Encoders.}
Table~\ref{tab:complexity} compares the dominant per-layer computational and
memory complexity of CHORD with representative channel-aware encoders. Relative
to the dense-transition realization, the structured scan reduces the dependence
on $Q$ from cubic to quadratic in computation and from quadratic to linear in
memory while evaluating the same coupled recurrence. Channel unification makes
the recurrent backbone depend on the fixed latent-channel count $Q$ rather than
the input electrode count $C$, while the unification step itself remains linear
in $C$. Consequently, CHORD's coupled backbone scales linearly with sequence
length, whereas the dominant mixing costs of the attention-based encoders scale
quadratically.

\begin{figure}[t]
  \centering
  \includegraphics[width=\columnwidth]{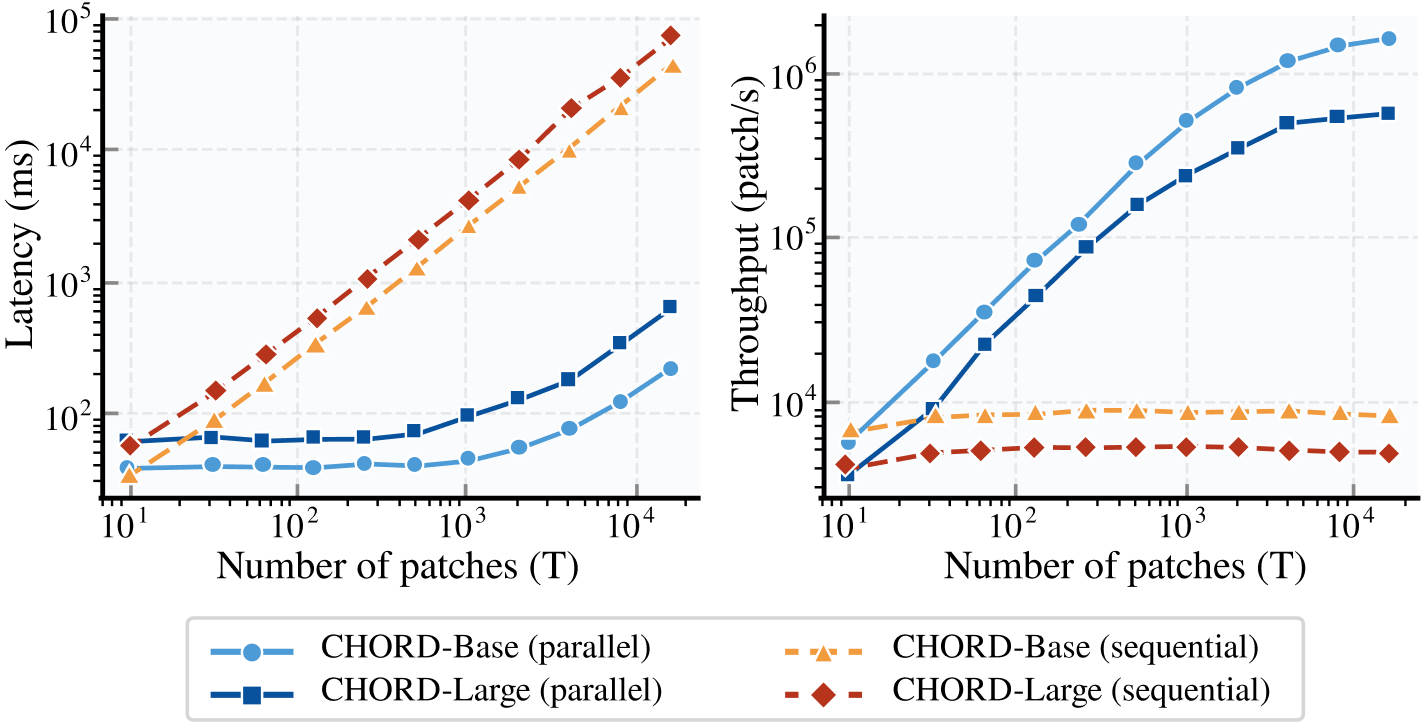}
  \caption{Parallel and sequential evaluation of CHORD-Base and CHORD-Large as
    the number of patches increases.}
  \label{fig:parallel_seq}
\end{figure}

\paragraph{Parallel Evaluation.}
To measure the practical benefit of time parallelization,
Figure~\ref{fig:parallel_seq} compares the deployed parallel scan with sequential
evaluation of the same CHORD-Base and CHORD-Large models as the sequence length
increases. For each configuration, latency and throughput are measured over 50
iterations after 15 warm-up iterations. Sequential latency grows linearly and its throughput saturates, whereas
the parallel scan's latency grows far more slowly and its throughput continues to
increase over the evaluated range. The gap between the two regimes widens
substantially as the sequence grows, demonstrating that the structured recurrence
can be evaluated efficiently for pretraining on long EEG sequences.

\begin{figure}[t]
  \centering
  \includegraphics[width=\columnwidth]{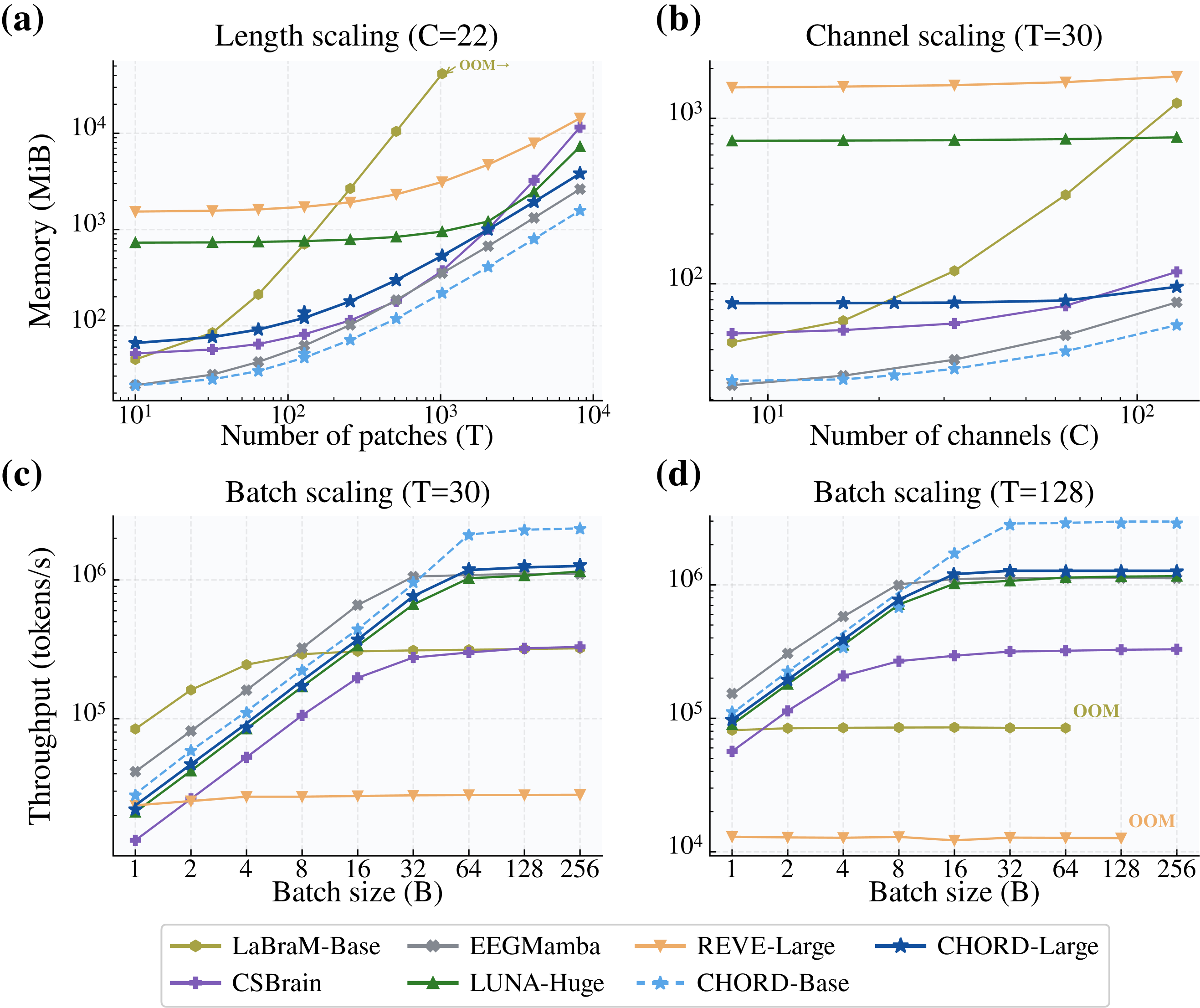}
  \caption{Peak inference memory across sequence-length and channel-count
    scaling (a,b), and throughput across batch-size scaling at $T=30$ and
    $T=128$ (c,d).}
  \label{fig:empirical_efficiency}
\end{figure}

\paragraph{Empirical Efficiency Scaling.}
We measure inference peak memory and throughput on a single NVIDIA RTX
A6000 (48\,GB). Figure~\ref{fig:empirical_efficiency}a varies sequence length
at $C=22$, Figure~\ref{fig:empirical_efficiency}b varies the input-channel count
at $T=30$, and Figures~\ref{fig:empirical_efficiency}c and~\ref{fig:empirical_efficiency}d
vary batch size at $T=30$ and $T=128$, respectively, with $C=22$. CHORD-Base maintains
the lowest peak memory across length and channel scaling. At larger
batches, CHORD-Base reaches the highest throughput, and CHORD-Large remains
competitive with the representative baselines. Together, these results show
that cross-channel coupling preserves practical scalability: the fixed
latent-channel representation limits memory growth with the input-channel
count, while parallel recurrent evaluation sustains high throughput for longer
inputs. OOM denotes failure beyond the last feasible setting.

\subsection{Newton-Linearized Scan Convergence}
\label{app:newton}

\begin{figure}[t]
  \centering
  \includegraphics[width=\columnwidth]{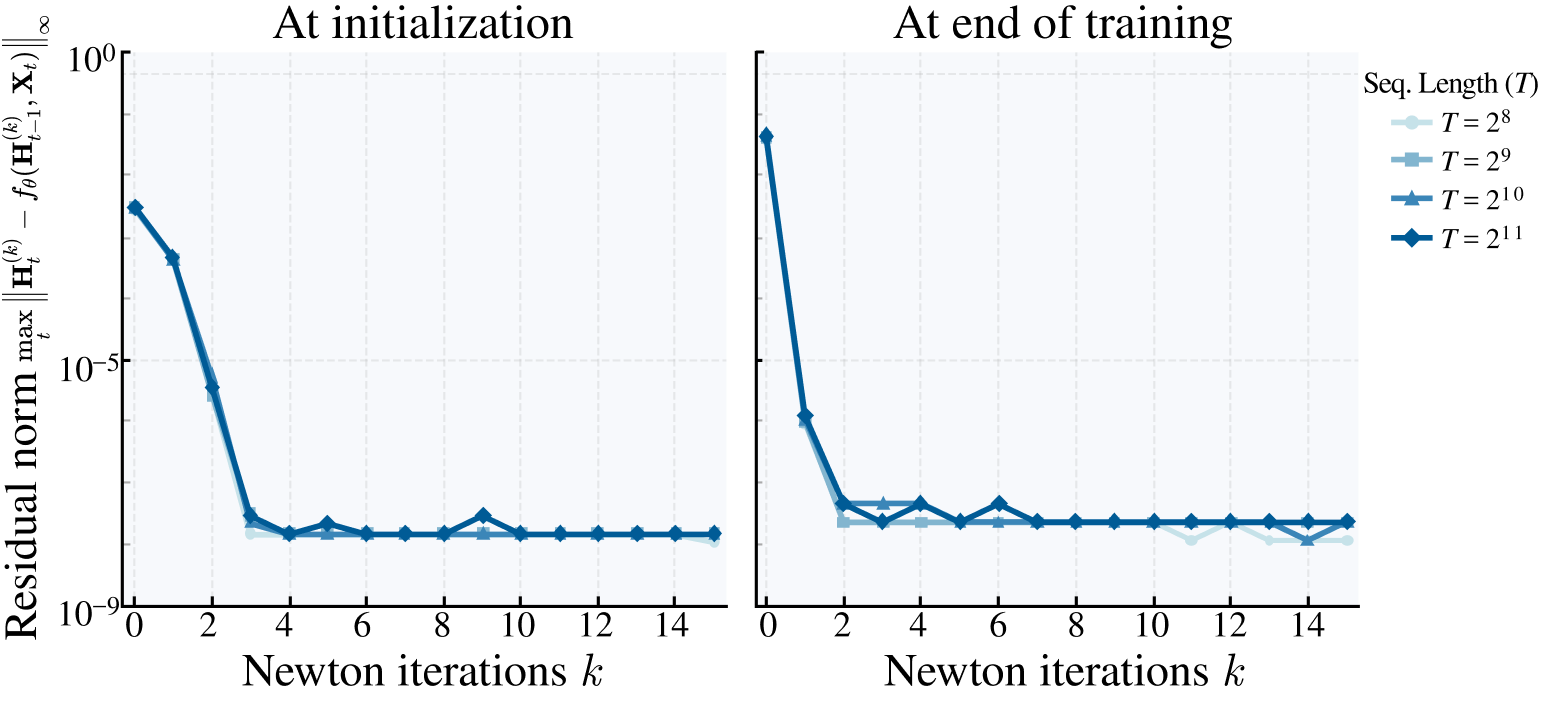}
  \caption{Residual norm of the Newton-linearized scan across sequence lengths
    at initialization (left) and at the end of training (right).}
  \label{fig:newton}
\end{figure}

To empirically assess the convergence of the parallel solver, we evaluate
the Newton-linearized scan across increasing sequence lengths at initialization
and at the end of training (Figure~\ref{fig:newton}). At both stages, the
residual decreases rapidly and reaches a stable numerical floor within a few
iterations, with closely aligned trajectories across the evaluated sequence
lengths.

Additionally, to assess numerical consistency, we compare the parallel scan and
a sequential unroll using identical weights and inputs. For a fixed randomly
initialized CHORD-Base, their maximum absolute output difference is
$1.3\times10^{-7}$, with a relative error below $2.2\times10^{-7}$ over
sequences of 10--1,000 patches. The discrepancy remains at the level of
single-precision round-off and does not increase with sequence length over this
range.
We further compare the implicit backward pass with sequential
backpropagation through time (BPTT).
Across the same sequence lengths, the relative $\ell_2$ discrepancies remain
below $8.5\times10^{-7}$ for input gradients and $4.4\times10^{-7}$ for the
concatenated parameter gradient.
These results show that the required Newton iteration count remains small
and that parallel evaluation is numerically consistent with sequential
computation in both the forward and backward passes across long sequences.

\begin{table*}[t]
  \centering
  {\small\setlength{\tabcolsep}{3pt}
  \renewcommand{\arraystretch}{1.08}
  \begin{tabular}{@{}p{0.22\textwidth}rrrp{0.57\textwidth}@{}}
    \toprule
    \textbf{Dataset} & \textbf{Subj.} & \textbf{Hrs.} &
    \textbf{Ch.} & \textbf{Description} \\
    \midrule
    TUEG~\cite{obeid2016temple}
      & 12,388 & 21,529 & 17--23
      & Routine inpatient and outpatient EEG studies from a broad clinical
        population, spanning normal and abnormal recordings and more than
        40 channel configurations.  \\
    BCI Comp.\ IV-I~\cite{blankertz2007bbci}
      & 7 & 8 & 59
      & High-density motor-imagery EEG acquired from seven participants. \\
    Inria BCI Chal.~\cite{margaux2012objective}
      & 16 & 30 & 55
      & Error-related EEG recorded during feedback in a P300-speller
        brain--computer interface paradigm. \\
    MASS~\cite{oreilly2014mass}
      & 62 & 523 & 20--21
      & Overnight polysomnography comprising EEG and complementary
        physiological signals from 62 participants. Only the 20--21 EEG
        channels are retained for pretraining. \\
    Raw EEG~\cite{trujillo2019mental}
      & 48 & 43 & 64
      & High-density EEG recordings collected during information-integration
        and rule-based categorization tasks. \\
    EEG Motor/Imagery~\cite{schalk2004bci2000}
      & 102 & 47 & 64
      & Resting-state and motor execution/imagery recordings involving
        unilateral and bilateral hand and foot movements. \\
    SEED-GER~\cite{liu2022crossculture}
      & 8 & 52 & 64
      & Multi-session EEG and eye-movement recordings from German participants
        viewing film clips that elicit positive, neutral, and negative emotion. \\
    SEED-IV~\cite{zheng2019emotionmeter}
      & 15 & 39 & 62
      & EEG and eye-movement recordings from 15 participants, each
        completing three film-based emotion-elicitation sessions spanning four
        categories. \\
    SEED-VII~\cite{jiang2025seedvii}
      & 20 & 89 & 64
      & EEG and eye-movement recordings collected over four sessions using 80
        film clips spanning seven emotion categories. \\
    \midrule
    \textbf{Total} & \textbf{12,666} & \textbf{$\sim$22,361} & -- & -- \\
    \bottomrule
  \end{tabular}}
  \caption{Information on the datasets used for pretraining.}
  \label{tab:pretrain}
\end{table*}

\begin{table}[t]
  \centering
  {\small\setlength{\tabcolsep}{3pt}
  \begin{tabular}{lcc}
    \toprule
    \textbf{Hyperparameter} & \textbf{CHORD-Base} & \textbf{CHORD-Large} \\
    \midrule
    CHORD-Mamba blocks & $8$ & $10$ \\
    Number of queries $Q$ & $4$ & $6$ \\
    Embedding dimension $D$ & $64$ & $96$ \\
    Expansion factor & \multicolumn{2}{c}{$4$} \\
    State size $N$ & $16$ & $16$ \\
    $\mathbf{B}/\mathbf{C}$ factorization rank & $4$ & $8$ \\
    Newton iterations & \multicolumn{2}{c}{$3$} \\
    \midrule
    Batch size per GPU & $512$ & $512$ \\
    Total batch size & $2{,}048$ & $2{,}048$ \\
    Peak learning rate & \multicolumn{2}{c}{$10^{-4}$} \\
    Minimum learning rate & \multicolumn{2}{c}{$10^{-6}$} \\
    Learning rate scheduler & \multicolumn{2}{c}{Cosine} \\
    Optimizer & \multicolumn{2}{c}{AdamW} \\
    Adam $(\beta_1,\beta_2)$ & \multicolumn{2}{c}{$(0.9, 0.98)$} \\
    Weight decay & \multicolumn{2}{c}{$0.05$} \\
    Total epochs & \multicolumn{2}{c}{$50$} \\
    Warm-up epochs & \multicolumn{2}{c}{$5$} \\
    Loss type & \multicolumn{2}{c}{Smooth-$\ell_1$} \\
    Specialization loss coefficient & \multicolumn{2}{c}{$10$} \\
    \midrule
    Gradient clipping & \multicolumn{2}{c}{$1$} \\
    Mask ratio & \multicolumn{2}{c}{$0.5$} \\
    Target encoder momentum & \multicolumn{2}{c}{$0.999 \rightarrow 1.0$} \\
    Precision & \multicolumn{2}{c}{bf16-mixed} \\
    \bottomrule
  \end{tabular}}
  \caption{Model configurations and hyperparameters.}
  \label{tab:pretrain_hp}
\end{table}

\section{Model and Pretraining Details}
\label{app:pretrain_hp}

\paragraph{Computational Environment.}
All experiments were conducted using NVIDIA RTX~A6000 GPUs with
Python~3.10, PyTorch~2.4, and CUDA~12.1. Pretraining on four GPUs required
approximately two days for CHORD-Base and four days for CHORD-Large.
Table~\ref{tab:pretrain_hp} summarizes the model configurations and pretraining
hyperparameters.

\paragraph{Implementation Details.}
For parameter efficiency, the input-dependent state-space matrices
$\mathbf{B}_{q,t}$ and $\mathbf{C}_{q,t}$ use factorization ranks of 4 and 8
in CHORD-Base and CHORD-Large, respectively; this factorization
does not change the form of the shared CLC coupling. Following target
normalization in latent-prediction
self-supervision~\cite{baevski2022data2vec}, we standardize
each teacher target token across its feature dimension before applying the
smooth-$\ell_1$ loss, keeping target scales comparable across tokens. During
training, we also add zero-mean Gaussian jitter with standard deviation $0.02$
to the normalized electrode coordinates, following the released LUNA
implementation~\cite{doner2025luna}. This spatial augmentation is intended to
reduce sensitivity to modest electrode-placement variation; evaluation uses
unperturbed coordinates.

\section{Pretraining Dataset Details}
\label{app:pretrain}

Table~\ref{tab:pretrain} provides a detailed summary of the nine public EEG
datasets used to construct the pretraining corpus. Recordings used for
downstream evaluation are strictly excluded from pretraining.
The resulting corpus comprises approximately 22,361 hours of EEG from 12,666
subjects across clinical, sleep, motor, cognitive, and affective settings, with
channel counts ranging from 17 to 64. This heterogeneity in recording
environments, experimental paradigms, and electrode configurations provides a
broad data foundation for learning representations across diverse EEG settings.

\paragraph{Common Corpus Preparation.}
All recordings are resampled to 200\,Hz and segmented into non-overlapping
30-second windows ($P{=}200$ samples per patch and $T{=}30$ patches per window).
Following prior EEG foundation-model preprocessing~\cite{jiang2024large,doner2025luna},
we apply a 0.1--75\,Hz band-pass filter and a 50- or 60-Hz notch filter to
remove power-line interference.
Following REVE~\cite{ouahidi2025reve}, each channel is independently standardized
within each window using z-score normalization. Electrode names are matched to a
canonical set under the standard 10--20/10--10 conventions, and the corresponding
three-dimensional coordinates are obtained from the MNE-Python standard montage
library~\cite{gramfort2013mne}.

\section{Downstream Evaluation Protocol and Dataset Details}
\label{app:downstream}

This section details the acquisition settings, preprocessing, prediction
targets, and data partitions for the 17 downstream datasets summarized in
Table~\ref{tab:downstream}. Unless noted otherwise, we resample each recording
to 200\,Hz and standardize every channel within each input window. We use
official partitions when they are available; otherwise, the dataset-specific
splits are given below.

\paragraph{Fine-Tuning Configuration.}
For fine-tuning, we jointly update the encoder and a task head that
attention-pools the encoder tokens over time and feeds the pooled representation
to a two-layer MLP. We use cross-entropy loss for classification and mean
squared error (MSE) for regression. Fine-tuning hyperparameters are listed in
Table~\ref{tab:finetune_hp}.

\begin{table}[t]
  \centering
  {\small\setlength{\tabcolsep}{6pt}
  \begin{tabular}{lc}
    \toprule
    \textbf{Hyperparameter} & \textbf{Setting} \\
    \midrule
    Batch size & $64$ \\
    Peak learning rate & $10^{-4}$ \\
    Minimum learning rate & $10^{-6}$ \\
    Learning rate scheduler & Cosine \\
    Optimizer & AdamW \\
    Adam $(\beta_1,\beta_2)$ & $(0.9, 0.999)$ \\
    Weight decay & $10^{-2}$ \\
    Maximum epochs & $50$ \\
    Warm-up epochs & $5$ \\
    Gradient clipping & $1$ \\
    \bottomrule
  \end{tabular}}
  \caption{Fine-tuning hyperparameters.}
  \label{tab:finetune_hp}
\end{table}

\paragraph{Baseline Evaluation.}
To ensure fair and consistent comparisons, we follow the
train/validation/test splits used in prior EEG foundation-model
evaluations~\cite{yang2023biot,jiang2024large,doner2025luna}.
Given the breadth of our downstream evaluation, we adopt the reporting
practice of recent EEG foundation-model studies, using directly comparable
results from prior work and controlled reproductions where needed~\cite{wang2025cbramod,zhou2025csbrain,ouahidi2025reve}.
When a reported result uses the same data split and evaluation protocol, we
report it directly; otherwise, or when comparability is unclear, we reproduce
the baseline using its released implementation and pretrained weights, with
hyperparameter tuning including the learning rate and weight decay and
selection by the primary validation metric.
Task-specific models are trained separately on each dataset. Full per-dataset
results are provided in Suppl.~\ref{app:full_results}, where each
table caption identifies values taken from the original papers.

\subsection{Motor Imagery and Emotion Recognition}

\textbf{BCIC-IV-2a}~\cite{tangermann2012review} contains 22-channel EEG
recorded at 250\,Hz from nine participants performing four motor-imagery tasks:
left hand, right hand, both feet, and tongue. Each participant completed two
sessions on separate days. Following the established
protocol~\cite{wang2025cbramod,zhou2025csbrain}, we extract the
$[2,6]$-second interval from each trial and partition participants 1--5, 6--7,
and 8--9 into the training, validation, and test sets,
respectively.

\textbf{FACED}~\cite{chen2023faced} contains recordings acquired at
250\,Hz from 123 participants while they watched affective film clips. We
exclude two horizontal electrooculography channels and retain 30 scalp EEG
channels. The dataset covers nine emotion categories: amusement, inspiration,
joy, tenderness, anger, fear, disgust, sadness, and neutral. We divide the
recordings into non-overlapping 10-second windows and use participants 1--80,
81--100, and 101--123 for training, validation, and testing, respectively,
following the subject-wise protocol adopted in prior
work~\cite{zhou2025csbrain}.

\textbf{SEED-V}~\cite{liu2022comparing} contains 62-channel EEG recorded at 1,000\,Hz from 16
participants over three affective-film sessions. Each session comprises 15
trials spanning happiness, sadness, neutrality, disgust, and fear. We partition
each session into its first, middle, and final five trials for training,
validation, and testing, respectively, following the established
$5{:}5{:}5$ protocol~\cite{wang2025cbramod,zhou2025csbrain}. The signals are
divided into 1-second windows.

\textbf{DREAMER}~\cite{katsigiannis2018dreamer} contains 14-channel EEG
recorded at 128\,Hz from 23 participants while they watched 18 film clips.
Participants rated each clip along the valence, arousal, and dominance
dimensions. We divide the recordings into 3-second windows and use the binarized
valence rating as the prediction target.
The 23 participants are partitioned subject-wise into participants 1--16,
17--19, and 20--23 for training, validation, and testing, respectively.

\subsection{Seizure Detection}

\textbf{CHB-MIT}~\cite{guttag2010chbmit}
comprises long-term scalp EEG from pediatric patients with intractable
epilepsy, organized into recording cases chb01--chb24.
The recordings were acquired at 256\,Hz using the international
10--20 system and labeled as seizure or non-seizure. Following the
preprocessing of BIOT and CBraMod~\cite{yang2023biot,wang2025cbramod}, we retain
16 common bipolar derivations and divide the signals into 10-second windows.
Cases chb01--chb20, chb21--chb22, and chb23--chb24 form the training,
validation, and test sets, respectively, following the case split of their
implementations.

\textbf{Siena}~\cite{detti2020siena} contains video-EEG recordings from
14 adults with epilepsy, acquired at 512\,Hz using the international 10--20
system. Seizure intervals were identified according to
International League Against Epilepsy (ILAE) criteria and
verified through electrophysiological and clinical review. We retain the 29
channels shared across participants and form 10-second windows. All recordings
from PN16 and PN17 are held out for testing;
for each of the other 12 participants, windows from each class are divided
$8{:}2$ between training and validation,
following the evaluation protocol of previous
work~\cite{zhou2025csbrain}.

\subsection{Sleep Staging}

\textbf{HMC}~\cite{alvarezestevez2021hmc} contains overnight
polysomnography from 151 adults. Four EEG derivations (F4--M1, C4--M1, O2--M1,
and C3--M2) were sampled at 256\,Hz and annotated by sleep experts according to
the American Academy of Sleep Medicine (AASM) guidelines. We retain the
resulting 30-second epochs with five labels
(Wake, N1, N2, N3, and REM) and assign the first 100, next 25, and remaining
26 participants to training, validation, and
testing, respectively,
following the established subject-wise partition in prior
work~\cite{zhou2025csbrain}.

\textbf{Sleep-EDFx}~\cite{kemp2000sleepedf}
provides overnight polysomnography from the expanded Sleep-EDF collection.
We use the Fpz--Cz and Pz--Oz EEG derivations and
retain the 30-second expert-scored epochs with five labels: Wake, N1, N2, N3,
and REM. Participants are partitioned subject-wise into training, validation,
and test sets using a $70{:}15{:}15$ ratio.

\subsection{Imagined Speech and Vigilance}

\textbf{BCIC2020-3}~\cite{jeong2022competition} contains
64-channel EEG recorded at 256\,Hz from 15 participants imagining five
speech-related words or phrases. Each example is a 3-second trial. We follow the
official per-participant partition of $60{:}10{:}10$ trials per class for
training, validation, and testing, respectively. This yields 4,500, 750, and
750 trials across the three splits.

\textbf{SEED-VIG}~\cite{zheng2017vigilance} provides EEG recorded during
simulated driving. We use 17-channel recordings sampled at 200\,Hz from 21
participants. Vigilance is quantified by
percentage of eyelid closure (PERCLOS), derived from synchronized eye
tracking.
Following the subject-independent protocol of prior
work~\cite{zhou2025csbrain}, we use 8-second windows, assigning participants
1--13, 14--17, and 18--21 to training, validation, and testing.

\subsection{Alzheimer's Disease and Mental-Disorder Screening}

\textbf{APAVA}~\cite{escudero2006apava} contains 16-channel resting-state
EEG recorded at 256\,Hz from 12 patients with Alzheimer's disease and 11
healthy controls. We divide the recordings into non-overlapping 5-second
windows for binary diagnosis. To prevent epochs from the same individual from
crossing partitions, participants are assigned to the training, validation, and
test sets at a $15{:}4{:}4$ ratio, respectively.

\textbf{Mumtaz2016}~\cite{mumtaz2016mdd} contains 19-channel EEG
recorded at 256\,Hz from 34 patients with major depressive disorder and 30
healthy controls. We use the eyes-open and eyes-closed sessions and obtain
7,143 five-second windows after the common preprocessing. The 30 healthy
controls are divided 20/4/6 and the 34 MDD patients 21/5/8 among the training,
validation, and test sets, respectively~\cite{wang2025cbramod}.

\begin{table*}[t]
  \centering
  {\small\setlength{\tabcolsep}{6pt}
  \begin{tabular}{lcccc}
    \toprule
    \textbf{Variant}
    & \textbf{TUEV}
    & \textbf{TUAB}
    & \textbf{P300-Speller}
    & \textbf{SEED-V} \\
    \midrule
    \textbf{Full model}
    & $\mathbf{0.680 \pm 0.028}$
    & $\mathbf{0.817 \pm 0.003}$
    & $\mathbf{0.653 \pm 0.011}$
    & $\mathbf{0.385 \pm 0.014}$ \\
    \midrule
    \rowcolor{tablegray}
    \multicolumn{5}{l}{\textit{Cross-channel mechanism}} \\
    \midrule
    \quad w/o cross-channel agg.
    & $0.649 \pm 0.007$$^{\ast}$
    & $0.786 \pm 0.004$$^{\ast\ast}$
    & $0.639 \pm 0.004$$^{\ast}$
    & $0.370 \pm 0.008$$^{\ast}$ \\
    \quad w/ post-SSM agg.
    & $0.646 \pm 0.014$$^{\ast\ast}$
    & $0.790 \pm 0.003$$^{\ast}$
    & $0.643 \pm 0.005$
    & $\underline{0.377 \pm 0.010}$ \\
    \quad w/ mean-pooling agg.
    & $0.672 \pm 0.012$$^{\ast}$
    & $0.806 \pm 0.002$$^{\ast}$
    & $\underline{0.648 \pm 0.006}$
    & $0.376 \pm 0.009$$^{\ast}$ \\
    \midrule
    \rowcolor{tablegray}
    \multicolumn{5}{l}{\textit{Backbone}} \\
    \midrule
    \quad Transformer
    & $0.661 \pm 0.026$$^{\ast}$
    & $0.799 \pm 0.002$
    & $0.644 \pm 0.002$$^{\ast}$
    & $\underline{0.377 \pm 0.005}$$^{\ast\ast}$ \\
    \midrule
    \rowcolor{tablegray}
    \multicolumn{5}{l}{\textit{Input embeddings}} \\
    \midrule
    \quad w/o spectral emb.
    & $0.666 \pm 0.012$$^{\ast}$
    & $0.806 \pm 0.002$$^{\ast}$
    & $0.636 \pm 0.004$$^{\ast\ast}$
    & $0.366 \pm 0.014$ \\
    \quad w/o temporal emb.
    & $0.628 \pm 0.021$$^{\ast\ast}$
    & $0.795 \pm 0.003$$^{\ast\ast}$
    & $0.621 \pm 0.002$$^{\ast\ast}$
    & $0.347 \pm 0.014$$^{\ast\ast}$ \\
    \midrule
    \rowcolor{tablegray}
    \multicolumn{5}{l}{\textit{Pretraining objective}} \\
    \midrule
    \quad w/o query specialization loss
    & $\underline{0.674 \pm 0.014}$$^{\ast}$
    & $\underline{0.810 \pm 0.002}$$^{\ast}$
    & $0.639 \pm 0.005$$^{\ast\ast}$
    & $0.366 \pm 0.008$ \\
    \bottomrule
  \end{tabular}}
  \caption{Extended component ablation. Best in \textbf{bold}; second-best
  \underline{underlined}. $^{\ast}p<0.05$ and $^{\ast\ast}p<0.01$
  indicate significance (paired two-sided $t$-tests; Holm-corrected).}
  \label{tab:ablation_full}
\end{table*}

\subsection{Temple University Hospital Clinical Benchmarks}

\textbf{TUEV}~\cite{obeid2016temple,harati2015differential} contains clinical EEG
annotated with six event types: spike and sharp wave, generalized periodic
epileptiform discharge, periodic lateralized epileptiform discharge, eye
movement, artifact, and background. We use 16 common bipolar channels and form
5-second windows. The predefined
test set is retained, while the subjects in the released training set are
divided $8{:}2$ into training and validation.

\textbf{TUAB}~\cite{obeid2016temple} contains routine clinical EEG with a normal
or abnormal label assigned to each recording. We use the same 16-channel
bipolar montage and form 10-second windows. We preserve the predefined test set
and divide the subjects
in the released training set $8{:}2$ into training and validation.

\textbf{TUSL}~\cite{obeid2016temple,vonweltin2017slowing} contains clinical
EEG events labeled as seizure, slowing, or complex background. We use the same
16-channel bipolar montage, form 10-second windows, and partition participants
subject-wise into training, validation, and test sets at a $6{:}2{:}2$ ratio. To
avoid pretraining--downstream subject leakage, all individuals appearing in
TUEV, TUAB, or TUSL are removed from the TUEG pretraining component, as
described in Suppl.~\ref{app:pretrain}.

\subsection{Workload and P300 Target Detection}

\textbf{Workload}~\cite{zyma2019arithmetic} contains 19-channel EEG recorded
at rest and during a mental-arithmetic task. We divide the recordings into
4-second windows and use the two conditions as the binary prediction target.
The 36 participants are partitioned subject-wise into training, validation, and
test sets at a $25{:}5{:}6$ ratio.

\textbf{P300-Speller}~\cite{ramele2018p300}
contains eight-channel EEG recorded at 250\,Hz from eight healthy participants
during a visual P300 copy-spelling task. We extract 1-second stimulus-locked
epochs and classify each epoch as target or
non-target. Participants 1--5, 6, and 7--8 are assigned to the training,
validation, and test sets, respectively.

\begin{figure}[t]
  \centering
  \includegraphics[width=\columnwidth]{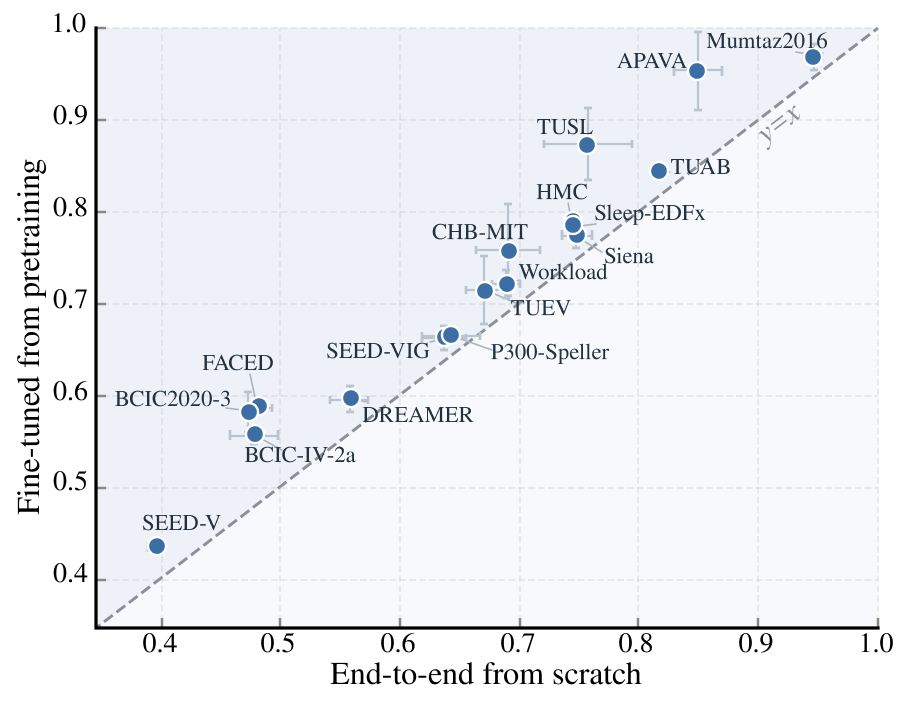}
  \caption{Effect of pretraining on CHORD-Large across 17 downstream
  datasets; error bars denote standard deviations.}
  \label{fig:pretraining_effect}
\end{figure}

\begin{table*}[t]
  \centering
  \setlength{\tabcolsep}{4pt}
  \small
  \begin{tabular}{lcccc}
    \toprule
    \textbf{$Q$} & \textbf{TUEV} & \textbf{TUAB} & \textbf{P300-Speller} & \textbf{SEED-V} \\
    \midrule
    $2$  & $0.664 \pm 0.017$$^{\ast\ast}$
         & \underline{$0.814 \pm 0.003$}
         & $0.610 \pm 0.029$$^{\ast\ast}$
         & $0.326 \pm 0.037$$^{\ast\ast}$ \\
    $\mathbf{4}$  & $\mathbf{0.680 \pm 0.028}$ & $\mathbf{0.817 \pm 0.003}$ & $\mathbf{0.653 \pm 0.011}$ & $\mathbf{0.385 \pm 0.014}$ \\
    $8$  & \underline{$0.678 \pm 0.017$}
         & $0.805 \pm 0.003$$^{\ast\ast}$
         & \underline{$0.646 \pm 0.005$}
         & $0.357 \pm 0.007$ \\
    $16$ & $0.668 \pm 0.017$$^{\ast}$
         & $0.797 \pm 0.003$$^{\ast\ast}$
         & $0.632 \pm 0.006$$^{\ast\ast}$
         & $\underline{0.372 \pm 0.005}$ \\
    \bottomrule
  \end{tabular}
  \caption{Effect of latent-channel count. Best in \textbf{bold}; second-best
    \underline{underlined}. $^{\ast}p<0.05$ and $^{\ast\ast}p<0.01$
    indicate significance against $Q{=}4$ (paired two-sided $t$-tests; Holm-corrected within each dataset).}
  \label{tab:query_count}
\end{table*}

\begin{table*}[t]
  \centering
  {\small\setlength{\tabcolsep}{6pt}
  \begin{tabular}{llccccc}
    \toprule
    \multirow{2}{*}{\textbf{Dataset}} & \multirow{2}{*}{\textbf{Method}}
    & \multicolumn{4}{c}{\textbf{Dropped channels}} & \multirow{2}{*}{\textbf{$\Delta_{0\to50\%}$} (pp)} \\
    \cmidrule(lr){3-6}
    & & 0\% & 10\% & 25\% & 50\% & \\
    \midrule
    \multirow{3}{*}{TUEV}
      & EEGNet
      & $0.456 \pm 0.044$$^{\ast\ast}$ & $0.441 \pm 0.017$$^{\ast\ast}$
      & $0.403 \pm 0.032$$^{\ast\ast}$ & $0.322 \pm 0.038$$^{\ast\ast}$
      & $-13.4$  \\
      & LaBraM-Base
      & \underline{$0.641 \pm 0.007$} & \underline{$0.608 \pm 0.019$}$^{\ast\ast}$
      & \underline{$0.585 \pm 0.023$}$^{\ast\ast}$ & \underline{$0.553 \pm 0.016$}$^{\ast\ast}$
      & \underline{$-8.8$}  \\
      & CHORD-Base
      & $\mathbf{0.680 \pm 0.028}$ & $\mathbf{0.677 \pm 0.012}$
      & $\mathbf{0.671 \pm 0.012}$ & $\mathbf{0.653 \pm 0.009}$
      & $\mathbf{-2.7}$ \\
    \midrule
    \multirow{3}{*}{TUAB}
      & EEGNet
      & $0.789 \pm 0.004$$^{\ast}$ & $0.756 \pm 0.005$$^{\ast\ast}$
      & $0.714 \pm 0.011$$^{\ast\ast}$ & $0.659 \pm 0.015$$^{\ast\ast}$
      & $-13.0$ \\
      & LaBraM-Base
      & \underline{$0.814 \pm 0.002$} & \underline{$0.793 \pm 0.003$}$^{\ast}$
      & \underline{$0.747 \pm 0.009$}$^{\ast\ast}$ & \underline{$0.697 \pm 0.048$}$^{\ast\ast}$
      & \underline{$-11.7$} \\
      & CHORD-Base
      & $\mathbf{0.817 \pm 0.003}$ & $\mathbf{0.804 \pm 0.003}$
      & $\mathbf{0.792 \pm 0.002}$ & $\mathbf{0.781 \pm 0.007}$
      & $\mathbf{-3.6}$ \\
    \midrule
    \multirow{3}{*}{SEED-V}
      & EEGNet
      & $0.301 \pm 0.006$$^{\ast\ast}$ & $0.265 \pm 0.004$$^{\ast\ast}$
      & $0.237 \pm 0.004$$^{\ast\ast}$ & $0.190 \pm 0.003$$^{\ast\ast}$
      & $-11.1$ \\
      & LaBraM-Base
      & \underline{$0.379 \pm 0.008$} & \underline{$0.339 \pm 0.005$}$^{\ast\ast}$
      & \underline{$0.307 \pm 0.008$}$^{\ast\ast}$ & \underline{$0.288 \pm 0.010$}$^{\ast\ast}$
      & \underline{$-9.1$} \\
      & CHORD-Base
      & $\mathbf{0.385 \pm 0.014}$ & $\mathbf{0.369 \pm 0.005}$
      & $\mathbf{0.356 \pm 0.005}$ & $\mathbf{0.331 \pm 0.006}$
      & $\mathbf{-5.4}$ \\
    \bottomrule
  \end{tabular}}
  \caption{Robustness under random input-channel dropout. Best in
    \textbf{bold}; second-best \underline{underlined}.
    $^{\ast}p<0.05$ and $^{\ast\ast}p<0.01$ indicate significance
    (paired two-sided $t$-tests; Holm-corrected).}
  \label{tab:dropout}
\end{table*}

\section{Additional Experimental Analyses}
\label{app:analyses}

\subsection{Effect of Pretraining}
\label{app:pretraining_effect}

Figure~\ref{fig:pretraining_effect} compares CHORD-Large initialized from
pretraining with the same architecture trained end-to-end from random
initialization. Pretraining improves the primary metric across all 17 datasets.
This consistent advantage over end-to-end training supports the transferability
of the learned representations across heterogeneous clinical and BCI settings.

\subsection{Extended Component Ablations}
\label{app:full_ablation}

Table~\ref{tab:ablation_full} evaluates CHORD-Base variants across four
heterogeneous downstream datasets. The full model achieves the highest mean
performance throughout. Removing cross-channel aggregation consistently lowers
performance, while mean pooling recovers part of the loss but remains below the
learned aggregation. Statistical tests provide additional support for this
pattern across most evaluated datasets, suggesting the value of input-dependent
coupling. The temporal embedding shows the clearest
contribution, whereas the spectral embedding and query-specialization objective
provide smaller gains that vary across datasets. The full model also remains
above the Transformer alternative on all four datasets.
Overall, the results show complementary contributions from adaptive
cross-channel coupling, temporal--spectral tokenization, query specialization,
and the structured recurrent backbone.

\subsection{Effect of Latent-Channel Count}
\label{app:query_count}

To assess sensitivity to the latent-channel count, we vary the number of
unification queries $Q$ from $2$ to $16$ in CHORD-Base while holding the
remaining architecture fixed (Table~\ref{tab:query_count}). Each configuration
is evaluated on TUEV, TUAB, P300-Speller, and SEED-V, spanning
clinical, out-of-corpus P300, and high-density emotion-recognition settings.
The default $Q{=}4$ achieves the highest performance on all four datasets.
Reducing the query count to $Q{=}2$ produces the largest decreases on P300-Speller
and SEED-V, while increasing it to $Q{=}8$ or $16$ does not provide consistent
gains.
The statistical tests show significant advantages for $Q{=}4$ in several
comparisons, although not consistently across all datasets and alternative query
counts. Thus, $Q{=}4$ provides an effective default within the evaluated
settings, while adaptive or task-aware selection of the latent-channel count
could further refine the balance between compression and representational
capacity.

\subsection{Robustness to Random Input-Channel Dropout}
\label{app:layout}

To assess CHORD's robustness to missing channels, we randomly drop input
channels at test time without retraining. We compare against two representative
baselines: EEGNet, a task-specific model, and LaBraM, a Transformer-based EEG
foundation model. Table~\ref{tab:dropout} reports mean BAcc over five seeds at
dropout rates from $0\%$ to $50\%$ on the clinical TUEV and TUAB datasets and
the 62-channel SEED-V dataset, which extends the evaluation to a higher-density
BCI setting.

Performance decreases monotonically as more channels are removed for all
models, but CHORD degrades more gradually and maintains the highest BAcc at
every dropout rate on all three datasets. Its advantage over the baselines
is statistically significant in most settings.
At $50\%$ dropout, its BAcc declines
by $2.7$--$5.4$ percentage points from the complete-input setting, compared
with $8.8$--$13.4$ points for the baselines. These trends suggest that CHORD
maintains robust performance as the proportion of missing input channels
increases.

\subsection{Class Dependence of CLC Weights}
\label{app:clc_class}

Beyond their temporal variation (Figure~\ref{fig:gating}b), we examine
whether the CLC weights $\boldsymbol{\alpha}_t$ depend on the input content.
We analyze five fine-tuned CHORD-Base models (different seeds) on 2,662 TUEV
test windows drawn from 158 recordings, excluding the first patch, where the
weights are uniform by construction. For each layer and patch, we measure
class dependence as the mean pairwise total-variation distance between the
class-conditional mean weight distributions. Because event classes in TUEV are
largely tied to individual recordings, we assess significance with a
recording-level permutation test that reassigns class profiles across
recordings (2,000 permutations), followed by Benjamini--Hochberg correction over
the layer--patch grid. The class dependence averages $0.243$ and is significant
in 159 of the 160 model--layer--patch cells. Computed only within recordings
that contain several classes, it rises to $0.318$ and is significant in all 160
cells, indicating that it does not merely reflect recording identity; these
within-recording comparisons, however, mainly involve eye movement, artifact,
and background, because epileptiform events rarely share a recording with other
classes.

The weights also respond to event timing. In each TUEV window, the annotated
event occupies the central patch. Comparing the epileptiform windows with the
background windows for one model, the first-layer distance between their mean
weight distributions is $0.059$ before the event patch and rises to $0.454$ at
it ($p<0.001$, segment-level permutation test with 2,000 permutations).
Throughout, the weights are close to a hard selection of a single latent
channel per step (normalized entropy $0.033$, mean top-1 weight $0.979$), so
their temporal variation corresponds to switching the latent channel that
drives the shared core.

We refrain from a physiological interpretation of these patterns. Each latent
channel is a learned mixture of electrodes (Figure~\ref{fig:gating}a),
deeper layers operate on increasingly abstract representations, and the
weights indicate which channel states feed the shared core rather than causal
interactions between brain regions. Relating the routing to electrode-level
spatial patterns of specific events is a direction for future work.

\subsection{Learned Representations}
\label{app:tsne}

\begin{figure}[t]
  \centering
  \includegraphics[width=\columnwidth]{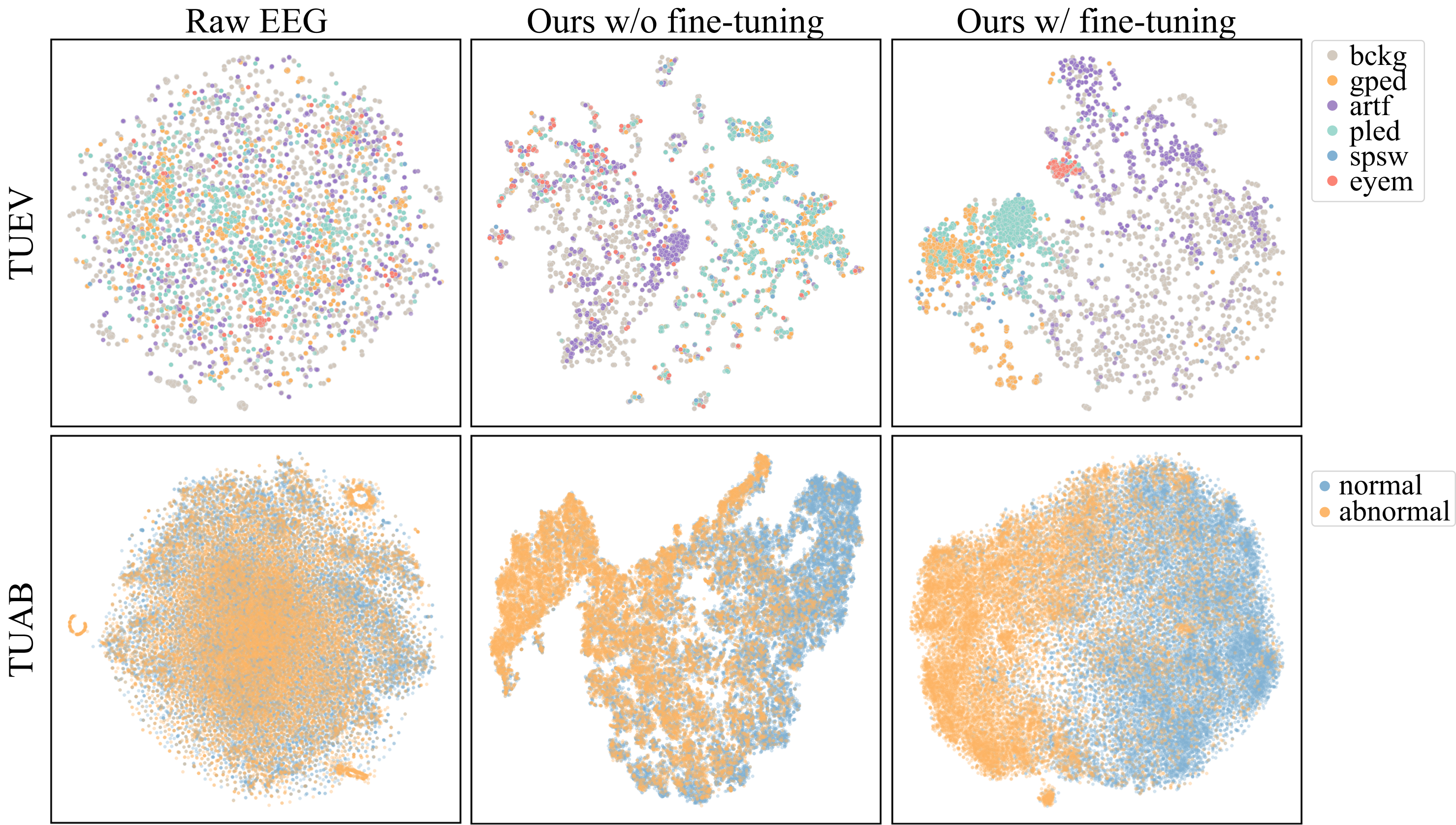}
  \caption{t-SNE of the representation on TUEV and TUAB.}
  \label{fig:tsne}
\end{figure}

To qualitatively assess the learned representations, we apply t-SNE to the raw
inputs and to the encoder outputs before and after fine-tuning on TUEV and TUAB
(Figure~\ref{fig:tsne}). Relative to the raw inputs, the pretrained representations
show clearer class-dependent organization, and fine-tuning further increases class
separation. Consistent with the linear-probe results, these qualitative patterns
suggest that pretraining captures task-relevant structure that can be further
refined with downstream supervision.

\makeatletter\setlength{\@fptop}{0pt}\makeatother
\clearpage
\makeatletter\setlength{\@fptop}{0pt plus 1fil}\makeatother
\onecolumn
\section{Full Downstream Results}
\label{app:full_results}

\begin{table*}[!h]
  \centering\renewcommand{\arraystretch}{0.85}
  {\small\setlength{\tabcolsep}{1mm}
  \begin{tabular}{l ccc ccc}
    \toprule
    \multirow{2}{*}{\textbf{Method}} & \multicolumn{3}{c}{\textbf{BCIC-IV-2a (4-class)}} & \multicolumn{3}{c}{\textbf{FACED (9-class)}} \\
    \cmidrule(lr){2-4} \cmidrule(lr){5-7}
    & BAcc$\uparrow$ & Cohen's $\kappa\uparrow$ & W-F1$\uparrow$ & BAcc$\uparrow$ & Cohen's $\kappa\uparrow$ & W-F1$\uparrow$ \\
    \midrule
    \rowcolor{tablegray}
    \multicolumn{7}{l}{\textit{Task-specific models}} \\
    \midrule
    EEGNet
    & $0.435 \pm 0.023$ & $0.247 \pm 0.031$ & $0.429 \pm 0.025$ & $0.423 \pm 0.008$ & $0.346 \pm 0.009$ & $0.477 \pm 0.009$ \\
    SPaRCNet
    & $0.472 \pm 0.011$ & $0.296 \pm 0.015$ & $0.442 \pm 0.019$ & $0.388 \pm 0.005$ & $0.321 \pm 0.005$ & $0.403 \pm 0.006$ \\
    ContraWR
    & $0.428 \pm 0.016$ & $0.237 \pm 0.021$ & $0.316 \pm 0.028$ & $0.489 \pm 0.026$ & $0.410 \pm 0.029$ & $0.485 \pm 0.027$ \\
    CNN-Transformer
    & $0.393 \pm 0.029$ & $0.191 \pm 0.039$ & $0.356 \pm 0.045$ & $0.419 \pm 0.025$ & $0.373 \pm 0.025$ & $0.480 \pm 0.048$ \\
    FFCL
    & $0.435 \pm 0.018$ & $0.247 \pm 0.025$ & $0.438 \pm 0.029$ & $0.454 \pm 0.007$ & $0.372 \pm 0.009$ & $0.452 \pm 0.006$ \\
    ST-Transformer
    & $0.412 \pm 0.006$ & $0.216 \pm 0.008$ & $0.377 \pm 0.028$ & $0.408 \pm 0.014$ & $0.330 \pm 0.015$ & $0.399 \pm 0.017$ \\
    \midrule
    CHORD-Base
    & $0.450 \pm 0.018$ & $0.267 \pm 0.024$ & $0.372 \pm 0.025$ & $0.462 \pm 0.014$ & $0.434 \pm 0.015$ & $0.487 \pm 0.013$ \\
    CHORD-Large
    & $0.478 \pm 0.020$ & $0.304 \pm 0.027$ & $0.429 \pm 0.059$ & $0.481 \pm 0.012$ & $0.453 \pm 0.015$ & $0.489 \pm 0.015$ \\
    \midrule
    \rowcolor{tablegray}
    \multicolumn{7}{l}{\textit{EEG foundation models}} \\
    \midrule
    BIOT
    & $0.425 \pm 0.019$ & $0.233 \pm 0.026$ & $0.472 \pm 0.026$ & $0.489 \pm 0.006$ & $0.401 \pm 0.006$ & $0.486 \pm 0.006$ \\
    LaBraM-Base
    & $0.402 \pm 0.021$ & $0.203 \pm 0.028$ & $0.424 \pm 0.030$ & $0.464 \pm 0.004$ & $0.423 \pm 0.005$ & $0.442 \pm 0.009$ \\
    CBraMod$^\dagger$
    & $0.514 \pm 0.007$ & $0.352 \pm 0.009$ & $0.498 \pm 0.009$ & $0.551 \pm 0.009$ & $0.504 \pm 0.012$ & $0.562 \pm 0.009$ \\
    CSBrain$^\dagger$
    & \underline{$0.566 \pm 0.007$} & \underline{$0.421 \pm 0.009$} & \underline{$0.564 \pm 0.009$} & $0.575 \pm 0.004$ & $0.520 \pm 0.004$ & \underline{$0.580 \pm 0.003$} \\
    REVE-Base$^\dagger$
    & $\mathbf{0.640 \pm 0.009}$ & $\mathbf{0.520 \pm 0.013}$ & $\mathbf{0.634 \pm 0.011}$ & $0.565 \pm 0.016$ & $0.508 \pm 0.019$ & $0.566 \pm 0.017$ \\
    REVE-Large
    & $0.514 \pm 0.006$ & $0.352 \pm 0.008$ & $0.497 \pm 0.015$ & \underline{$0.578 \pm 0.012$} & \underline{$0.522 \pm 0.012$} & $0.577 \pm 0.009$ \\
    LUNA-Base
    & $0.417 \pm 0.015$ & $0.223 \pm 0.020$ & $0.390 \pm 0.015$ & $0.457 \pm 0.027$ & $0.380 \pm 0.030$ & $0.493 \pm 0.026$ \\
    LUNA-Large
    & $0.457 \pm 0.016$ & $0.276 \pm 0.021$ & $0.478 \pm 0.031$ & $0.472 \pm 0.082$ & $0.442 \pm 0.090$ & $0.470 \pm 0.083$ \\
    LUNA-Huge
    & $0.481 \pm 0.002$ & $0.308 \pm 0.003$ & $0.528 \pm 0.017$ & $0.540 \pm 0.112$ & $0.506 \pm 0.124$ & $0.526 \pm 0.116$ \\
    EEGMamba$^\dagger$
    & $0.464 \pm 0.004$ & $0.285 \pm 0.006$ & $0.443 \pm 0.004$ & $0.565 \pm 0.010$ & $0.513 \pm 0.013$ & $0.567 \pm 0.008$ \\
    LuMamba-Tiny
    & $0.408 \pm 0.015$ & $0.211 \pm 0.020$ & $0.380 \pm 0.013$ & $0.451 \pm 0.014$ & $0.381 \pm 0.016$ & $0.449 \pm 0.013$ \\
    \midrule
    CHORD-Base
    & $0.535 \pm 0.008$ & $0.380 \pm 0.009$ & $0.510 \pm 0.020$ & $0.511 \pm 0.007$ & $0.479 \pm 0.009$ & $0.517 \pm 0.009$ \\
    CHORD-Large & $0.557 \pm 0.010$ & $0.409 \pm 0.015$ & $0.551 \pm 0.018$ & $\mathbf{0.587 \pm 0.004}$ & $\mathbf{0.546 \pm 0.004}$ & $\mathbf{0.582 \pm 0.005}$ \\
    \bottomrule
  \end{tabular}}
  \caption{Motor imagery and emotion recognition. Best in \textbf{bold}; second-best \underline{underlined}.
  $^\dagger$ Original-paper values: CBraMod, CSBrain, and REVE-Base on
  both datasets; EEGMamba on FACED.}
  \label{tab:full_bci_faced}
\end{table*}

\begin{table*}[!h]
  \centering\renewcommand{\arraystretch}{0.85}
  {\small\setlength{\tabcolsep}{1mm}
  \begin{tabular}{l ccc ccc}
    \toprule
    \multirow{2}{*}{\textbf{Method}} & \multicolumn{3}{c}{\textbf{SEED-V (5-class)}} & \multicolumn{3}{c}{\textbf{DREAMER (2-class)}} \\
    \cmidrule(lr){2-4} \cmidrule(lr){5-7}
    & BAcc$\uparrow$ & Cohen's $\kappa\uparrow$ & W-F1$\uparrow$ & BAcc$\uparrow$ & AUC-PR$\uparrow$ & AUROC$\uparrow$ \\
    \midrule
    \rowcolor{tablegray}
    \multicolumn{7}{l}{\textit{Task-specific models}} \\
    \midrule
    EEGNet & $0.301 \pm 0.006$ & $0.163 \pm 0.007$ & $0.297 \pm 0.007$ & $0.531 \pm 0.003$ & $0.413 \pm 0.013$ & $0.540 \pm 0.009$ \\
    SPaRCNet & $0.297 \pm 0.003$ & $0.121 \pm 0.005$ & $0.309 \pm 0.005$ & $0.547 \pm 0.007$ & $0.428 \pm 0.005$ & $0.557 \pm 0.006$ \\
    ContraWR & $0.340 \pm 0.004$ & $0.174 \pm 0.006$ & $0.341 \pm 0.005$ & $0.536 \pm 0.003$ & $0.449 \pm 0.021$ & $0.543 \pm 0.008$ \\
    CNN-Transformer & $0.322 \pm 0.006$ & $0.197 \pm 0.009$ & $0.297 \pm 0.015$ & $0.503 \pm 0.007$ & $0.390 \pm 0.025$ & $0.507 \pm 0.030$ \\
    FFCL & $0.282 \pm 0.010$ & $0.103 \pm 0.015$ & $0.275 \pm 0.018$ & $0.531 \pm 0.010$ & $0.440 \pm 0.015$ & $0.532 \pm 0.011$ \\
    ST-Transformer & $0.233 \pm 0.004$ & $0.096 \pm 0.006$ & $0.231 \pm 0.011$ & $0.539 \pm 0.004$ & $0.428 \pm 0.008$ & $0.554 \pm 0.010$ \\
    \midrule
    CHORD-Base & $0.360 \pm 0.011$ & $0.202 \pm 0.013$ & $0.367 \pm 0.011$ & $0.534 \pm 0.026$ & $0.444 \pm 0.033$ & $0.564 \pm 0.041$ \\
    CHORD-Large & $0.396 \pm 0.007$ & $0.222 \pm 0.008$ & $0.383 \pm 0.005$ & $0.558 \pm 0.016$ & $0.459 \pm 0.028$ & $0.577 \pm 0.023$ \\
    \midrule
    \rowcolor{tablegray}
    \multicolumn{7}{l}{\textit{EEG foundation models}} \\
    \midrule
    BIOT & $0.400 \pm 0.006$ & $0.252 \pm 0.007$ & $0.405 \pm 0.005$ & $0.542 \pm 0.009$ & $0.439 \pm 0.016$ & $0.556 \pm 0.028$ \\
    LaBraM-Base & $0.379 \pm 0.008$ & $0.241 \pm 0.009$ & $0.354 \pm 0.012$ & $0.557 \pm 0.004$ & $0.445 \pm 0.014$ & $0.568 \pm 0.005$ \\
    CBraMod$^\dagger$ & $0.409 \pm 0.010$ & $0.257 \pm 0.014$ & $0.410 \pm 0.011$ & \underline{$0.575 \pm 0.013$} & $0.460 \pm 0.022$ & $0.583 \pm 0.029$ \\
    CSBrain$^\dagger$ & \underline{$0.420 \pm 0.003$} & \underline{$0.279 \pm 0.003$} & \underline{$0.428 \pm 0.002$} & $0.555 \pm 0.006$ & $0.438 \pm 0.014$ & $0.562 \pm 0.018$ \\
    REVE-Base & $0.330 \pm 0.080$ & $0.139 \pm 0.099$ & $0.301 \pm 0.108$ & $0.557 \pm 0.013$ & $0.450 \pm 0.008$ & $0.570 \pm 0.017$ \\
    REVE-Large & $0.362 \pm 0.025$ & $0.202 \pm 0.031$ & $0.368 \pm 0.025$ & $0.560 \pm 0.012$ & $0.444 \pm 0.017$ & $0.572 \pm 0.016$ \\
    LUNA-Base$^\dagger$ & $0.373 \pm 0.010$ & $0.183 \pm 0.010$ & $0.339 \pm 0.009$ & $0.549 \pm 0.011$ & $0.452 \pm 0.013$ & $0.570 \pm 0.010$ \\
    LUNA-Large$^\dagger$ & $0.392 \pm 0.007$ & $0.207 \pm 0.004$ & $0.359 \pm 0.001$ & $0.555 \pm 0.003$ & \underline{$0.467 \pm 0.015$} & \underline{$0.589 \pm 0.019$} \\
    LUNA-Huge$^\dagger$ & $0.390 \pm 0.010$ & $0.204 \pm 0.010$ & $0.351 \pm 0.005$ & $0.562 \pm 0.004$ & $0.440 \pm 0.011$ & $0.582 \pm 0.009$ \\
    EEGMamba & $0.335 \pm 0.004$ & $0.185 \pm 0.005$ & $0.353 \pm 0.004$ & $0.544 \pm 0.005$ & $0.441 \pm 0.008$ & $0.546 \pm 0.010$ \\
    LuMamba-Tiny & $0.357 \pm 0.008$ & $0.199 \pm 0.011$ & $0.365 \pm 0.009$ & $0.542 \pm 0.005$ & $0.433 \pm 0.005$ & $0.551 \pm 0.006$ \\
    \midrule
    CHORD-Base & $0.385 \pm 0.014$ & $0.240 \pm 0.017$ & $0.394 \pm 0.025$ & $0.561 \pm 0.007$ & \underline{$0.467 \pm 0.019$} & $0.577 \pm 0.009$ \\
    CHORD-Large & $\mathbf{0.435 \pm 0.002}$ & $\mathbf{0.280 \pm 0.002}$ & $\mathbf{0.442 \pm 0.002}$ & $\mathbf{0.596 \pm 0.014}$ & $\mathbf{0.473 \pm 0.010}$ & $\mathbf{0.597 \pm 0.020}$ \\
    \bottomrule
  \end{tabular}}
  \caption{Emotion recognition. Best in \textbf{bold}; second-best \underline{underlined}.
  $^\dagger$ Original-paper values: CBraMod, CSBrain, and all LUNA
  variants on SEED-V.}
  \label{tab:full_emotion}
\end{table*}

\begin{table*}[!h]
  \centering\renewcommand{\arraystretch}{0.85}
  {\small\setlength{\tabcolsep}{1mm}
  \begin{tabular}{l ccc ccc}
    \toprule
    \multirow{2}{*}{\textbf{Method}} & \multicolumn{3}{c}{\textbf{CHB-MIT (2-class)}} & \multicolumn{3}{c}{\textbf{Siena (2-class)}} \\
    \cmidrule(lr){2-4} \cmidrule(lr){5-7}
    & BAcc$\uparrow$ & AUC-PR$\uparrow$ & AUROC$\uparrow$ & BAcc$\uparrow$ & AUC-PR$\uparrow$ & AUROC$\uparrow$ \\
    \midrule
    \rowcolor{tablegray}
    \multicolumn{7}{l}{\textit{Task-specific models}} \\
    \midrule
    EEGNet & $0.586 \pm 0.011$ & $0.205 \pm 0.021$ & $0.678 \pm 0.015$ & $0.695 \pm 0.058$ & $0.314 \pm 0.132$ & $0.747 \pm 0.053$ \\
    SPaRCNet & $0.551 \pm 0.009$ & $0.106 \pm 0.001$ & $0.560 \pm 0.019$ & $0.698 \pm 0.007$ & $0.436 \pm 0.012$ & $0.717 \pm 0.020$ \\
    ContraWR & $0.624 \pm 0.014$ & $0.208 \pm 0.002$ & $0.632 \pm 0.030$ & $0.713 \pm 0.006$ & $0.401 \pm 0.082$ & $0.789 \pm 0.020$ \\
    CNN-Transformer & $0.500 \pm 0.000$ & $0.113 \pm 0.001$ & $0.620 \pm 0.024$ & $0.729 \pm 0.018$ & $0.428 \pm 0.034$ & $0.781 \pm 0.011$ \\
    FFCL & $0.641 \pm 0.014$ & $0.360 \pm 0.002$ & $0.694 \pm 0.064$ & $0.689 \pm 0.007$ & $0.403 \pm 0.057$ & $0.826 \pm 0.015$ \\
    ST-Transformer & $0.639 \pm 0.012$ & $0.385 \pm 0.022$ & $0.702 \pm 0.030$ & $0.722 \pm 0.010$ & $0.314 \pm 0.091$ & $0.802 \pm 0.026$ \\
    \midrule
    CHORD-Base & $0.655 \pm 0.018$ & $0.381 \pm 0.035$ & $0.687 \pm 0.022$ & $0.728 \pm 0.013$ & $0.387 \pm 0.036$ & $0.822 \pm 0.013$ \\
    CHORD-Large & $0.691 \pm 0.027$ & $0.402 \pm 0.067$ & $0.730 \pm 0.032$ & $0.748 \pm 0.012$ & $0.416 \pm 0.050$ & $0.849 \pm 0.017$ \\
    \midrule
    \rowcolor{tablegray}
    \multicolumn{7}{l}{\textit{EEG foundation models}} \\
    \midrule
    BIOT$^\dagger$ & $0.707 \pm 0.046$ & $0.328 \pm 0.046$ & $0.876 \pm 0.028$ & $0.726 \pm 0.025$ & $0.379 \pm 0.090$ & $0.780 \pm 0.093$ \\
    LaBraM-Base & $0.647 \pm 0.012$ & $0.306 \pm 0.096$ & $0.702 \pm 0.095$ & \underline{$0.768 \pm 0.005$} & $0.320 \pm 0.026$ & $0.893 \pm 0.008$ \\
    CBraMod$^\dagger$ & $0.740 \pm 0.028$ & $0.369 \pm 0.038$ & $0.889 \pm 0.015$ & $0.757 \pm 0.031$ & $0.471 \pm 0.043$ & $0.843 \pm 0.012$ \\
    CSBrain$^\dagger$ & $0.726 \pm 0.012$ & $\mathbf{0.516 \pm 0.045}$ & \underline{$0.892 \pm 0.032$} & $0.766 \pm 0.047$ & \underline{$0.487 \pm 0.034$} & $\mathbf{0.908 \pm 0.012}$ \\
    REVE-Base & $0.650 \pm 0.020$ & $0.324 \pm 0.042$ & $0.675 \pm 0.105$ & $0.730 \pm 0.022$ & $0.375 \pm 0.044$ & $0.842 \pm 0.014$ \\
    REVE-Large & $0.700 \pm 0.025$ & $0.394 \pm 0.031$ & $0.785 \pm 0.042$ & $0.752 \pm 0.022$ & $0.380 \pm 0.058$ & $0.872 \pm 0.028$ \\
    LUNA-Base & $0.640 \pm 0.020$ & $0.325 \pm 0.051$ & $0.671 \pm 0.027$ & $0.713 \pm 0.027$ & $0.288 \pm 0.072$ & $0.835 \pm 0.052$ \\
    LUNA-Large & $0.669 \pm 0.056$ & $0.394 \pm 0.124$ & $0.730 \pm 0.054$ & $0.729 \pm 0.027$ & $0.332 \pm 0.082$ & \underline{$0.906 \pm 0.027$} \\
    LUNA-Huge & $0.689 \pm 0.042$ & $0.434 \pm 0.097$ & $0.751 \pm 0.072$ & $0.698 \pm 0.021$ & $0.397 \pm 0.088$ & $0.801 \pm 0.026$ \\
    EEGMamba$^\dagger$ & \underline{$0.745 \pm 0.025$} & $0.389 \pm 0.042$ & $\mathbf{0.894 \pm 0.016}$ & $0.694 \pm 0.016$ & $0.427 \pm 0.016$ & $0.883 \pm 0.016$ \\
    LuMamba-Tiny & $0.590 \pm 0.027$ & $0.203 \pm 0.097$ & $0.678 \pm 0.076$ & $0.724 \pm 0.010$ & $0.392 \pm 0.056$ & $0.751 \pm 0.010$ \\
    \midrule
    CHORD-Base
    & $0.715 \pm 0.018$ & $0.411 \pm 0.035$ & $0.787 \pm 0.022$
    & $0.753 \pm 0.004$ & $0.455 \pm 0.030$ & $0.850 \pm 0.017$ \\
    CHORD-Large
    & $\mathbf{0.758 \pm 0.050}$ & \underline{$0.477 \pm 0.068$} & $0.879 \pm 0.043$
    & $\mathbf{0.775 \pm 0.013}$ & $\mathbf{0.497 \pm 0.045}$ & $0.890 \pm 0.021$ \\
    \bottomrule
  \end{tabular}}
  \caption{Seizure detection. Best in \textbf{bold}; second-best \underline{underlined}.
  $^\dagger$ Original-paper values: BIOT, CBraMod, and EEGMamba on
  CHB-MIT; CSBrain on both datasets.}
  \label{tab:full_seizure}
\end{table*}

\begin{table*}[!h]
  \centering\renewcommand{\arraystretch}{0.85}
  {\small\setlength{\tabcolsep}{1mm}
  \begin{tabular}{l ccc ccc}
    \toprule
    \multirow{2}{*}{\textbf{Method}} & \multicolumn{3}{c}{\textbf{HMC (5-class)}} & \multicolumn{3}{c}{\textbf{Sleep-EDFx (5-class)}} \\
    \cmidrule(lr){2-4} \cmidrule(lr){5-7}
    & BAcc$\uparrow$ & Cohen's $\kappa\uparrow$ & W-F1$\uparrow$ & BAcc$\uparrow$ & Cohen's $\kappa\uparrow$ & W-F1$\uparrow$ \\
    \midrule
    \rowcolor{tablegray}
    \multicolumn{7}{l}{\textit{Task-specific models}} \\
    \midrule
    EEGNet & $0.677 \pm 0.014$ & $0.559 \pm 0.027$ & $0.638 \pm 0.027$ & $0.611 \pm 0.016$ & $0.523 \pm 0.070$ & $0.645 \pm 0.048$ \\
    SPaRCNet & $0.641 \pm 0.002$ & $0.561 \pm 0.006$ & $0.641 \pm 0.006$ & $0.656 \pm 0.003$ & $0.672 \pm 0.013$ & $0.689 \pm 0.006$ \\
    ContraWR & $0.652 \pm 0.002$ & $0.573 \pm 0.004$ & $0.647 \pm 0.003$ & $0.694 \pm 0.002$ & $0.659 \pm 0.005$ & $0.691 \pm 0.002$ \\
    CNN-Transformer & $0.650 \pm 0.003$ & $0.582 \pm 0.004$ & $0.688 \pm 0.004$ & $0.714 \pm 0.002$ & $0.676 \pm 0.007$ & $0.711 \pm 0.003$ \\
    FFCL & $0.620 \pm 0.004$ & $0.576 \pm 0.006$ & $0.651 \pm 0.006$ & $0.710 \pm 0.002$ & $0.664 \pm 0.010$ & $0.684 \pm 0.005$ \\
    ST-Transformer & $0.607 \pm 0.002$ & $0.517 \pm 0.011$ & $0.603 \pm 0.014$ & $0.661 \pm 0.003$ & $0.650 \pm 0.013$ & $0.674 \pm 0.005$ \\
    \midrule
    CHORD-Base & $0.719 \pm 0.003$ & $0.631 \pm 0.004$ & $0.703 \pm 0.005$ & $0.728 \pm 0.005$ & $0.675 \pm 0.020$ & $0.709 \pm 0.010$ \\
    CHORD-Large & $0.745 \pm 0.005$ & $0.695 \pm 0.015$ & $0.748 \pm 0.011$ & $0.745 \pm 0.004$ & $0.720 \pm 0.009$ & $0.737 \pm 0.005$ \\
    \midrule
    \rowcolor{tablegray}
    \multicolumn{7}{l}{\textit{EEG foundation models}} \\
    \midrule
    BIOT & $0.651 \pm 0.049$ & $0.625 \pm 0.053$ & $0.676 \pm 0.048$ & $0.739 \pm 0.005$ & $0.769 \pm 0.008$ & $0.794 \pm 0.005$ \\
    LaBraM-Base & $0.679 \pm 0.004$ & $0.664 \pm 0.003$ & $0.695 \pm 0.006$ & $0.719 \pm 0.005$ & $0.704 \pm 0.004$ & $0.748 \pm 0.002$ \\
    CBraMod & $0.718 \pm 0.003$ & $0.659 \pm 0.007$ & $0.736 \pm 0.004$ & $0.732 \pm 0.007$ & $0.744 \pm 0.008$ & $0.790 \pm 0.005$ \\
    CSBrain$^\dagger$ & $0.735 \pm 0.005$ & $0.682 \pm 0.005$ & $0.751 \pm 0.004$ & $0.761 \pm 0.008$ & $0.720 \pm 0.020$ & $0.763 \pm 0.009$ \\
    REVE-Base$^\dagger$ & $0.740 \pm 0.008$ & \underline{$0.698 \pm 0.008$} & \underline{$0.764 \pm 0.007$} & $0.731 \pm 0.005$ & $0.757 \pm 0.019$ & $0.820 \pm 0.009$ \\
    REVE-Large & $0.750 \pm 0.015$ & $0.679 \pm 0.010$ & $0.762 \pm 0.010$ & $0.742 \pm 0.026$ & $0.774 \pm 0.017$ & $0.841 \pm 0.014$ \\
    LUNA-Base & $0.714 \pm 0.002$ & $0.671 \pm 0.008$ & $0.753 \pm 0.008$ & $0.747 \pm 0.004$ & $0.735 \pm 0.023$ & $0.785 \pm 0.011$ \\
    LUNA-Large & $0.724 \pm 0.006$ & $0.671 \pm 0.010$ & $0.748 \pm 0.006$ & $0.765 \pm 0.006$ & $0.768 \pm 0.025$ & $0.786 \pm 0.011$ \\
    LUNA-Huge & $0.733 \pm 0.004$ & $0.666 \pm 0.008$ & $0.745 \pm 0.011$ & $0.760 \pm 0.027$ & \underline{$0.797 \pm 0.006$} & $0.813 \pm 0.024$ \\
    EEGMamba & $0.651 \pm 0.002$ & $0.590 \pm 0.003$ & $0.681 \pm 0.001$ & $0.763 \pm 0.015$ & $0.752 \pm 0.045$ & $0.845 \pm 0.023$ \\
    LuMamba-Tiny & $0.717 \pm 0.006$ & $0.631 \pm 0.004$ & $0.717 \pm 0.006$ & $0.743 \pm 0.003$ & $0.714 \pm 0.015$ & $0.829 \pm 0.007$ \\
    \midrule
    CHORD-Base & \underline{$0.752 \pm 0.002$} & $0.682 \pm 0.005$ & $0.752 \pm 0.006$ & \underline{$0.768 \pm 0.004$} & $0.782 \pm 0.006$ & \underline{$0.850 \pm 0.004$} \\
    CHORD-Large & $\mathbf{0.788 \pm 0.006}$ & $\mathbf{0.720 \pm 0.005}$ & $\mathbf{0.771 \pm 0.006}$ & $\mathbf{0.785 \pm 0.003}$ & $\mathbf{0.815 \pm 0.010}$ & $\mathbf{0.868 \pm 0.006}$ \\
    \bottomrule
  \end{tabular}}
  \caption{Sleep staging. Best in \textbf{bold}; second-best \underline{underlined}.
  $^\dagger$ Original-paper values: CSBrain and REVE-Base on HMC.}
  \label{tab:full_sleep}
\end{table*}

\begin{table*}[!h]
  \centering\renewcommand{\arraystretch}{0.85}
  {\small\setlength{\tabcolsep}{1mm}
  \begin{tabular}{l ccc ccc}
    \toprule
    \multirow{2}{*}{\textbf{Method}} & \multicolumn{3}{c}{\textbf{BCIC2020-3 (5-class)}} & \multicolumn{3}{c}{\textbf{SEED-VIG (regression)}} \\
    \cmidrule(lr){2-4} \cmidrule(lr){5-7}
    & BAcc$\uparrow$ & Cohen's $\kappa\uparrow$ & W-F1$\uparrow$ & PCC$\uparrow$ & $R^2\uparrow$ & RMSE$\downarrow$ \\
    \midrule
    \rowcolor{tablegray}
    \multicolumn{7}{l}{\textit{Task-specific models}} \\
    \midrule
    EEGNet & $0.429 \pm 0.009$ & $0.286 \pm 0.011$ & $0.407 \pm 0.008$ & $0.518 \pm 0.080$ & $0.144 \pm 0.120$ & $0.293 \pm 0.017$ \\
    SPaRCNet & $0.411 \pm 0.019$ & $0.264 \pm 0.023$ & $0.390 \pm 0.023$ & $0.586 \pm 0.017$ & $0.232 \pm 0.028$ & $0.278 \pm 0.005$ \\
    ContraWR & $0.422 \pm 0.011$ & $0.278 \pm 0.014$ & $0.351 \pm 0.015$ & $0.548 \pm 0.043$ & $0.190 \pm 0.041$ & $0.285 \pm 0.006$ \\
    CNN-Transformer & $0.439 \pm 0.006$ & $0.299 \pm 0.008$ & $0.403 \pm 0.006$ & $0.608 \pm 0.014$ & $0.231 \pm 0.017$ & $0.277 \pm 0.003$ \\
    FFCL & $0.432 \pm 0.008$ & $0.290 \pm 0.010$ & $0.395 \pm 0.014$ & $0.528 \pm 0.022$ & $0.164 \pm 0.021$ & $0.290 \pm 0.003$ \\
    ST-Transformer & $0.439 \pm 0.008$ & $0.299 \pm 0.010$ & $0.415 \pm 0.011$ & $0.509 \pm 0.033$ & $0.137 \pm 0.043$ & $0.294 \pm 0.006$ \\
    \midrule
    CHORD-Base & $0.444 \pm 0.010$ & $0.305 \pm 0.012$ & $0.386 \pm 0.019$ & $0.614 \pm 0.017$ & $0.243 \pm 0.024$ & $0.276 \pm 0.004$ \\
    CHORD-Large & $0.473 \pm 0.006$ & $0.341 \pm 0.007$ & $0.410 \pm 0.009$ & $0.637 \pm 0.018$ & $0.306 \pm 0.016$ & $0.264 \pm 0.003$ \\
    \midrule
    \rowcolor{tablegray}
    \multicolumn{7}{l}{\textit{EEG foundation models}} \\
    \midrule
    BIOT
    & $0.489 \pm 0.008$ & $0.361 \pm 0.010$ & $0.479 \pm 0.008$ & $0.612 \pm 0.082$ & $0.121 \pm 0.060$ & $0.297 \pm 0.008$ \\
    LaBraM-Base
    & $0.464 \pm 0.006$ & $0.330 \pm 0.008$ & $0.490 \pm 0.004$ & $0.590 \pm 0.031$ & $0.187 \pm 0.046$ & $0.286 \pm 0.007$ \\
    CBraMod$^\dagger$
    & $0.537 \pm 0.011$ & $0.422 \pm 0.016$ & $0.538 \pm 0.010$ & $0.646 \pm 0.010$ & $0.337 \pm 0.007$ & $0.259 \pm 0.004$ \\
    CSBrain$^\dagger$
    & $\mathbf{0.600 \pm 0.019}$ & $\mathbf{0.501 \pm 0.023}$ & $\mathbf{0.600 \pm 0.019}$ & $0.631 \pm 0.036$ & $0.236 \pm 0.052$ & $0.277 \pm 0.009$ \\
    REVE-Base$^\dagger$
    & $0.564 \pm 0.012$ & $0.454 \pm 0.015$ & $0.563 \pm 0.012$ & $0.584 \pm 0.110$ & $0.299 \pm 0.093$ & $0.265 \pm 0.014$ \\
    REVE-Large
    & $0.518 \pm 0.042$ & $0.397 \pm 0.048$ & $0.482 \pm 0.035$ & \underline{$0.652 \pm 0.066$} & $0.310 \pm 0.071$ & $0.263 \pm 0.011$ \\
    LUNA-Base
    & $0.499 \pm 0.007$ & $0.374 \pm 0.009$ & $0.468 \pm 0.008$ & $0.606 \pm 0.084$ & $0.259 \pm 0.116$ & $0.273 \pm 0.019$ \\
    LUNA-Large & $0.498 \pm 0.008$ & $0.373 \pm 0.010$ & $0.490 \pm 0.010$ & $0.639 \pm 0.018$ & $0.308 \pm 0.037$ & $0.264 \pm 0.007$ \\
    LUNA-Huge & $0.534 \pm 0.022$ & $0.418 \pm 0.020$ & $0.501 \pm 0.030$ & $0.645 \pm 0.029$ & \underline{$0.344 \pm 0.082$} & \underline{$0.257 \pm 0.011$} \\
    EEGMamba$^\dagger$ & $0.531 \pm 0.011$ & $0.418 \pm 0.016$ & $0.535 \pm 0.008$ & $0.571 \pm 0.017$ & $0.276 \pm 0.042$ & $0.270 \pm 0.007$ \\
    LuMamba-Tiny & $0.469 \pm 0.009$ & $0.336 \pm 0.011$ & $0.460 \pm 0.008$ & $0.610 \pm 0.035$ & $0.325 \pm 0.037$ & $0.260 \pm 0.006$ \\
    \midrule
    CHORD-Base & $0.540 \pm 0.012$ & $0.421 \pm 0.022$ & $0.490 \pm 0.015$ & $0.635 \pm 0.015$ & $0.333 \pm 0.024$ & $0.259 \pm 0.004$ \\
    CHORD-Large & \underline{$0.582 \pm 0.022$} & \underline{$0.484 \pm 0.020$} & \underline{$0.582 \pm 0.023$} & $\mathbf{0.663 \pm 0.014}$ & $\mathbf{0.348 \pm 0.028}$ & $\mathbf{0.256 \pm 0.004}$ \\
    \bottomrule
  \end{tabular}}
  \caption{Imagined speech and vigilance estimation. Best in \textbf{bold}; second-best \underline{underlined}.
  $^\dagger$ Original-paper values: CBraMod and CSBrain on both datasets;
  REVE-Base and EEGMamba on BCIC2020-3.}
  \label{tab:full_speech_vigilance}
\end{table*}

\begin{table*}[!h]
  \centering\renewcommand{\arraystretch}{0.85}
  {\small\setlength{\tabcolsep}{1mm}
  \begin{tabular}{l ccc ccc}
    \toprule
    \multirow{2}{*}{\textbf{Method}} & \multicolumn{3}{c}{\textbf{APAVA (2-class)}} & \multicolumn{3}{c}{\textbf{Mumtaz2016 (2-class)}} \\
    \cmidrule(lr){2-4} \cmidrule(lr){5-7}
    & BAcc$\uparrow$ & AUC-PR$\uparrow$ & AUROC$\uparrow$ & BAcc$\uparrow$ & AUC-PR$\uparrow$ & AUROC$\uparrow$ \\
    \midrule
    \rowcolor{tablegray}
    \multicolumn{7}{l}{\textit{Task-specific models}} \\
    \midrule
    EEGNet
    & $0.769 \pm 0.020$ & $0.877 \pm 0.038$ & $0.846 \pm 0.047$
    & $0.913 \pm 0.010$ & $0.982 \pm 0.005$ & $0.978 \pm 0.007$ \\
    SPaRCNet
    & $0.774 \pm 0.016$ & $0.838 \pm 0.045$ & $0.799 \pm 0.053$
    & $0.934 \pm 0.014$ & $0.991 \pm 0.004$ & $0.968 \pm 0.006$ \\
    ContraWR
    & $0.782 \pm 0.013$ & $0.849 \pm 0.046$ & $0.812 \pm 0.047$
    & $0.925 \pm 0.016$ & $0.987 \pm 0.004$ & $0.973 \pm 0.005$ \\
    CNN-Transformer
    & $0.791 \pm 0.056$ & $0.907 \pm 0.073$ & $0.888 \pm 0.069$
    & $0.940 \pm 0.013$ & $0.979 \pm 0.023$ & $0.966 \pm 0.045$ \\
    FFCL
    & $0.792 \pm 0.017$ & $0.808 \pm 0.037$ & $0.813 \pm 0.027$
    & $0.944 \pm 0.010$ & $0.991 \pm 0.002$ & $0.979 \pm 0.003$ \\
    ST-Transformer
    & $0.761 \pm 0.023$ & $0.874 \pm 0.043$ & $0.845 \pm 0.038$
    & $0.925 \pm 0.004$ & $0.982 \pm 0.003$ & $0.959 \pm 0.004$ \\
    \midrule
    CHORD-Base
    & $0.828 \pm 0.028$ & $0.899 \pm 0.016$ & $0.890 \pm 0.021$
    & $0.938 \pm 0.009$ & $0.981 \pm 0.009$ & $0.981 \pm 0.007$ \\
    CHORD-Large
    & $0.849 \pm 0.020$ & $0.924 \pm 0.008$ & $0.919 \pm 0.009$
    & $0.946 \pm 0.007$ & $0.989 \pm 0.002$ & $0.987 \pm 0.002$ \\
    \midrule
    \rowcolor{tablegray}
    \multicolumn{7}{l}{\textit{EEG foundation models}} \\
    \midrule
    BIOT
    & $0.905 \pm 0.036$ & $0.935 \pm 0.006$ & $0.932 \pm 0.009$
    & $0.917 \pm 0.009$ & $0.977 \pm 0.013$ & $0.970 \pm 0.017$ \\
    LaBraM-Base
    & $0.771 \pm 0.021$ & $0.841 \pm 0.040$ & $0.832 \pm 0.054$
    & $0.938 \pm 0.001$ & $0.962 \pm 0.013$ & $0.973 \pm 0.029$ \\
    CBraMod$^\dagger$
    & $0.784 \pm 0.012$ & $0.834 \pm 0.009$ & $0.821 \pm 0.010$
    & $0.956 \pm 0.006$ & $0.992 \pm 0.003$ & $0.992 \pm 0.003$ \\
    CSBrain$^\dagger$
    & $0.769 \pm 0.022$ & $0.842 \pm 0.058$ & $0.835 \pm 0.035$
    & $0.964 \pm 0.016$ & $0.994 \pm 0.003$ & $\mathbf{0.996 \pm 0.002}$ \\
    REVE-Base$^\dagger$
    & $0.804 \pm 0.013$ & $0.968 \pm 0.033$ & $0.956 \pm 0.044$
    & $0.964 \pm 0.010$ & $\mathbf{0.996 \pm 0.001}$ & $\mathbf{0.996 \pm 0.002}$ \\
    REVE-Large
    & $0.829 \pm 0.020$ & $0.963 \pm 0.025$ & $0.935 \pm 0.028$
    & \underline{$0.967 \pm 0.009$} & $0.960 \pm 0.015$ & $0.968 \pm 0.015$ \\
    LUNA-Base
    & $0.812 \pm 0.060$ & $0.870 \pm 0.111$ & $0.864 \pm 0.058$
    & $0.923 \pm 0.007$ & $0.979 \pm 0.003$ & $0.975 \pm 0.003$ \\
    LUNA-Large
    & $0.821 \pm 0.074$ & $0.893 \pm 0.054$ & $0.887 \pm 0.048$
    & $0.929 \pm 0.005$ & $0.975 \pm 0.015$ & $0.973 \pm 0.014$ \\
    LUNA-Huge
    & $0.874 \pm 0.021$ & $0.946 \pm 0.054$ & $0.922 \pm 0.048$
    & $0.938 \pm 0.090$ & $0.961 \pm 0.066$ & $0.949 \pm 0.089$ \\
    EEGMamba
    & $0.732 \pm 0.021$ & $0.812 \pm 0.013$ & $0.746 \pm 0.026$
    & $0.959 \pm 0.002$ & $0.959 \pm 0.001$ & $0.977 \pm 0.005$ \\
    LuMamba-Tiny
    & $0.890 \pm 0.023$ & $0.962 \pm 0.006$ & $0.958 \pm 0.009$
    & $0.886 \pm 0.004$ & $0.929 \pm 0.023$ & $0.926 \pm 0.007$ \\
    \midrule
    CHORD-Base
    & \underline{$0.937 \pm 0.022$} & \underline{$0.972 \pm 0.014$} & \underline{$0.960 \pm 0.013$}
    & $0.951 \pm 0.010$ & $0.984 \pm 0.005$ & $0.983 \pm 0.005$ \\
    CHORD-Large
    & $\mathbf{0.954 \pm 0.022}$ & $\mathbf{0.982 \pm 0.011}$ & $\mathbf{0.970 \pm 0.016}$
    & $\mathbf{0.970 \pm 0.014}$ & \underline{$0.995 \pm 0.007$} & \underline{$0.994 \pm 0.011$} \\
    \bottomrule
  \end{tabular}}
  \caption{Alzheimer's disease detection and mental-disorder screening. Best in \textbf{bold}; second-best \underline{underlined}.
  $^\dagger$ Original-paper values: CBraMod, CSBrain, and REVE-Base on
  Mumtaz2016.}
  \label{tab:full_mental}
\end{table*}

\begin{table*}[!h]
  \centering\renewcommand{\arraystretch}{0.85}
  {\small\setlength{\tabcolsep}{1mm}
  \begin{tabular}{l ccc ccc}
    \toprule
    \multirow{2}{*}{\textbf{Method}} & \multicolumn{3}{c}{\textbf{TUEV (6-class)}} & \multicolumn{3}{c}{\textbf{TUAB (2-class)}} \\
    \cmidrule(lr){2-4} \cmidrule(lr){5-7}
    & BAcc$\uparrow$ & Cohen's $\kappa\uparrow$ & W-F1$\uparrow$ & BAcc$\uparrow$ & AUC-PR$\uparrow$ & AUROC$\uparrow$ \\
    \midrule
    \rowcolor{tablegray}
    \multicolumn{7}{l}{\textit{Task-specific models}} \\
    \midrule
    EEGNet & $0.456 \pm 0.044$ & $0.406 \pm 0.054$ & $0.700 \pm 0.027$ & $0.789 \pm 0.004$ & $0.850 \pm 0.007$ & $0.861 \pm 0.002$ \\
    SPaRCNet & $0.420 \pm 0.007$ & $0.394 \pm 0.033$ & $0.698 \pm 0.021$ & $0.788 \pm 0.009$ & $0.831 \pm 0.007$ & $0.854 \pm 0.012$ \\
    ContraWR & $0.520 \pm 0.017$ & $0.509 \pm 0.019$ & $0.760 \pm 0.011$ & $0.767 \pm 0.005$ & $0.851 \pm 0.002$ & $0.855 \pm 0.003$ \\
    CNN-Transformer & $0.496 \pm 0.015$ & $0.468 \pm 0.025$ & $0.740 \pm 0.015$ & $0.761 \pm 0.008$ & $0.853 \pm 0.007$ & $0.855 \pm 0.007$ \\
    FFCL & $0.412 \pm 0.033$ & $0.388 \pm 0.033$ & $0.696 \pm 0.015$ & $0.772 \pm 0.008$ & $0.861 \pm 0.005$ & $0.860 \pm 0.005$ \\
    ST-Transformer & $0.431 \pm 0.029$ & $0.309 \pm 0.030$ & $0.629 \pm 0.019$ & $0.747 \pm 0.005$ & $0.808 \pm 0.006$ & $0.831 \pm 0.002$ \\
    \midrule
    CHORD-Base & $0.652 \pm 0.021$ & $0.568 \pm 0.038$ & $0.760 \pm 0.022$ & $0.798 \pm 0.008$ & $0.887 \pm 0.004$ & $0.875 \pm 0.004$ \\
    CHORD-Large & $0.671 \pm 0.016$ & $0.623 \pm 0.019$ & $0.786 \pm 0.012$ & $0.817 \pm 0.004$ & $0.895 \pm 0.005$ & $0.891 \pm 0.005$ \\
    \midrule
    \rowcolor{tablegray}
    \multicolumn{7}{l}{\textit{EEG foundation models}} \\
    \midrule
    BIOT$^\dagger$ & $0.528 \pm 0.023$ & $0.527 \pm 0.025$ & $0.749 \pm 0.008$ & $0.796 \pm 0.006$ & $0.879 \pm 0.002$ & $0.882 \pm 0.004$ \\
    LaBraM-Base$^\dagger$ & $0.641 \pm 0.007$ & $0.664 \pm 0.009$ & $0.831 \pm 0.005$ & $0.814 \pm 0.002$ & $0.897 \pm 0.002$ & $0.902 \pm 0.001$ \\
    CBraMod$^\dagger$ & $0.667 \pm 0.011$ & $0.677 \pm 0.010$ & $0.834 \pm 0.006$ & $0.789 \pm 0.003$ & $0.864 \pm 0.006$ & $0.861 \pm 0.001$ \\
    CSBrain$^\dagger$ & \underline{$0.690 \pm 0.006$} & \underline{$0.683 \pm 0.005$} & $0.833 \pm 0.006$ & $0.817 \pm 0.004$ & $0.901 \pm 0.007$ & $0.896 \pm 0.005$ \\
    REVE-Base$^\dagger$ & $0.676 \pm 0.023$ & $0.678 \pm 0.020$ & \underline{$0.845 \pm 0.013$} & \underline{$0.832 \pm 0.001$} & $\mathbf{0.928 \pm 0.001}$ & \underline{$0.925 \pm 0.001$} \\
    REVE-Large & $0.685 \pm 0.020$ & $0.681 \pm 0.019$ & $0.838 \pm 0.013$ & $0.807 \pm 0.016$ & $0.891 \pm 0.021$ & $0.886 \pm 0.015$ \\
    LUNA-Base$^\dagger$ & $0.642 \pm 0.010$ & $0.621 \pm 0.014$ & $0.792 \pm 0.011$ & $0.806 \pm 0.001$ & $0.895 \pm 0.002$ & $0.887 \pm 0.001$ \\
    LUNA-Large$^\dagger$ & $0.659 \pm 0.022$ & $0.637 \pm 0.021$ & $0.802 \pm 0.014$ & $0.810 \pm 0.001$ & $0.899 \pm 0.001$ & $0.892 \pm 0.001$ \\
    LUNA-Huge$^\dagger$ & $0.676 \pm 0.011$ & $0.660 \pm 0.019$ & $0.835 \pm 0.008$ & $0.816 \pm 0.001$ & $0.903 \pm 0.001$ & $0.896 \pm 0.001$ \\
    EEGMamba & $0.644 \pm 0.006$ & $0.578 \pm 0.006$ & $0.754 \pm 0.006$ & $0.788 \pm 0.004$ & $0.877 \pm 0.008$ & $0.880 \pm 0.004$ \\
    LuMamba-Tiny$^\dagger$ & $0.636 \pm 0.014$ & $0.646 \pm 0.020$ & $0.801 \pm 0.011$ & $0.810 \pm 0.002$ & $0.892 \pm 0.003$ & $0.883 \pm 0.004$ \\
    \midrule
    CHORD-Base & $0.680 \pm 0.028$ & $0.673 \pm 0.032$ & $0.821 \pm 0.020$ & $0.817 \pm 0.003$ & $0.893 \pm 0.005$ & $0.889 \pm 0.004$ \\
    CHORD-Large & $\mathbf{0.715 \pm 0.037}$ & $\mathbf{0.697 \pm 0.053}$ & $\mathbf{0.856 \pm 0.032}$ & $\mathbf{0.845 \pm 0.002}$ & \underline{$0.924 \pm 0.002$} & $\mathbf{0.927 \pm 0.002}$ \\
    \bottomrule
  \end{tabular}}
  \caption{Clinical event classification and abnormality detection. Best in \textbf{bold}; second-best \underline{underlined}.
  $^\dagger$ Original-paper values: BIOT, LaBraM-Base, CBraMod, CSBrain,
  and REVE-Base on both datasets; all LUNA variants and LuMamba-Tiny on TUAB.}
  \label{tab:full_clinical}
\end{table*}

\begin{table*}[!h]
  \centering\renewcommand{\arraystretch}{0.85}
  {\small\setlength{\tabcolsep}{1mm}
  \begin{tabular}{l ccc ccc}
    \toprule
    \multirow{2}{*}{\textbf{Method}} & \multicolumn{3}{c}{\textbf{TUSL (3-class)}} & \multicolumn{3}{c}{\textbf{Workload (2-class)}} \\
    \cmidrule(lr){2-4} \cmidrule(lr){5-7}
    & BAcc$\uparrow$ & Cohen's $\kappa\uparrow$ & W-F1$\uparrow$ & BAcc$\uparrow$ & AUC-PR$\uparrow$ & AUROC$\uparrow$ \\
    \midrule
    \rowcolor{tablegray}
    \multicolumn{7}{l}{\textit{Task-specific models}} \\
    \midrule
    EEGNet & $0.480 \pm 0.094$ & $0.220 \pm 0.104$ & $0.487 \pm 0.102$ & $0.632 \pm 0.022$ & $0.589 \pm 0.041$ & $0.635 \pm 0.033$ \\
    SPaRCNet & $0.430 \pm 0.076$ & $0.229 \pm 0.118$ & $0.426 \pm 0.088$ & $0.627 \pm 0.025$ & $0.607 \pm 0.042$ & $0.656 \pm 0.023$ \\
    ContraWR & $0.599 \pm 0.040$ & $0.391 \pm 0.058$ & $0.566 \pm 0.040$ & $0.660 \pm 0.035$ & $0.645 \pm 0.038$ & $0.694 \pm 0.053$ \\
    CNN-Transformer & $0.359 \pm 0.032$ & $0.103 \pm 0.007$ & $0.288 \pm 0.127$ & $0.602 \pm 0.025$ & $0.592 \pm 0.092$ & $0.609 \pm 0.078$ \\
    FFCL & $0.328 \pm 0.025$ & $0.101 \pm 0.013$ & $0.347 \pm 0.012$ & $0.571 \pm 0.016$ & $0.598 \pm 0.024$ & $0.588 \pm 0.025$ \\
    ST-Transformer & $0.385 \pm 0.032$ & $0.102 \pm 0.022$ & $0.387 \pm 0.168$ & $0.613 \pm 0.015$ & $0.581 \pm 0.011$ & $0.624 \pm 0.013$ \\
    \midrule
    CHORD-Base & $0.670 \pm 0.032$ & $0.576 \pm 0.021$ & $0.673 \pm 0.047$ & $0.673 \pm 0.012$ & $0.650 \pm 0.024$ & $0.693 \pm 0.006$ \\
    CHORD-Large & $0.757 \pm 0.037$ & $0.666 \pm 0.019$ & $0.698 \pm 0.045$ & $0.689 \pm 0.012$ & $0.688 \pm 0.018$ & $0.696 \pm 0.025$ \\
    \midrule
    \rowcolor{tablegray}
    \multicolumn{7}{l}{\textit{EEG foundation models}} \\
    \midrule
    BIOT & $0.637 \pm 0.078$ & $0.579 \pm 0.131$ & $0.607 \pm 0.099$ & $0.673 \pm 0.010$ & $0.635 \pm 0.047$ & $0.699 \pm 0.025$ \\
    LaBraM-Base & $0.648 \pm 0.057$ & $0.597 \pm 0.125$ & $0.693 \pm 0.116$ & $0.641 \pm 0.014$ & $0.654 \pm 0.047$ & $0.671 \pm 0.025$ \\
    CBraMod & $0.781 \pm 0.024$ & $0.671 \pm 0.030$ & $0.778 \pm 0.023$ & $0.692 \pm 0.017$ & $0.707 \pm 0.043$ & $0.701 \pm 0.030$ \\
    CSBrain$^\dagger$ & \underline{$0.857 \pm 0.024$} & $0.783 \pm 0.027$ & $0.857 \pm 0.018$ & $0.684 \pm 0.010$ & $0.684 \pm 0.031$ & $0.716 \pm 0.018$ \\
    REVE-Base & $0.729 \pm 0.054$ & $0.532 \pm 0.053$ & $0.693 \pm 0.045$ & $0.697 \pm 0.030$ & $0.704 \pm 0.039$ & $0.709 \pm 0.046$ \\
    REVE-Large & $0.813 \pm 0.056$ & $0.712 \pm 0.078$ & $0.809 \pm 0.052$ & \underline{$0.706 \pm 0.037$} & \underline{$0.711 \pm 0.048$} & $0.728 \pm 0.047$ \\
    LUNA-Base & $0.644 \pm 0.039$ & $0.625 \pm 0.065$ & $0.682 \pm 0.048$ & $0.656 \pm 0.021$ & $0.627 \pm 0.040$ & $0.673 \pm 0.021$ \\
    LUNA-Large & $0.687 \pm 0.038$ & $0.659 \pm 0.058$ & $0.737 \pm 0.086$ & $0.660 \pm 0.014$ & $0.659 \pm 0.037$ & $0.691 \pm 0.022$ \\
    LUNA-Huge & $0.746 \pm 0.025$ & $0.720 \pm 0.038$ & $0.760 \pm 0.082$ & $0.693 \pm 0.025$ & $0.678 \pm 0.070$ & $0.693 \pm 0.028$ \\
    EEGMamba & $0.675 \pm 0.030$ & $0.599 \pm 0.038$ & $0.676 \pm 0.025$ & $0.666 \pm 0.011$ & $0.677 \pm 0.009$ & $0.685 \pm 0.004$ \\
    LuMamba-Tiny & $0.667 \pm 0.040$ & $0.489 \pm 0.063$ & $0.649 \pm 0.052$ & $0.638 \pm 0.020$ & $0.611 \pm 0.041$ & $0.642 \pm 0.033$ \\
    \midrule
    CHORD-Base
    & $0.817 \pm 0.003$ & \underline{$0.786 \pm 0.005$} & \underline{$0.859 \pm 0.004$}
    & $0.697 \pm 0.027$ & $0.684 \pm 0.052$ & \underline{$0.739 \pm 0.036$} \\
    CHORD-Large
    & $\mathbf{0.874 \pm 0.029}$ & $\mathbf{0.815 \pm 0.016}$ & $\mathbf{0.877 \pm 0.015}$
    & $\mathbf{0.721 \pm 0.015}$ & $\mathbf{0.721 \pm 0.020}$ & $\mathbf{0.760 \pm 0.021}$ \\
    \bottomrule
  \end{tabular}}
  \caption{Slowing-event classification and workload estimation. Best in \textbf{bold}; second-best \underline{underlined}.
  $^\dagger$ Original-paper values: CSBrain on TUSL.}
  \label{tab:full_slowing_workload}
\end{table*}

\clearpage
\twocolumn[{
  \centering\renewcommand{\arraystretch}{0.85}
  {\small\setlength{\tabcolsep}{1mm}
  \begin{tabular}{l ccc}
    \toprule
    \multirow{2}{*}{\textbf{Method}} & \multicolumn{3}{c}{\textbf{P300-Speller (2-class)}} \\
    \cmidrule(lr){2-4}
    & BAcc$\uparrow$ & AUC-PR$\uparrow$ & AUROC$\uparrow$ \\
    \midrule
    \rowcolor{tablegray}
    \multicolumn{4}{l}{\textit{Task-specific models}} \\
    \midrule
    EEGNet & $0.562 \pm 0.002$ & $0.288 \pm 0.011$ & $0.586 \pm 0.004$ \\
    SPaRCNet & $0.574 \pm 0.006$ & $0.294 \pm 0.012$ & $0.577 \pm 0.007$ \\
    ContraWR & $0.548 \pm 0.004$ & $0.315 \pm 0.007$ & $0.596 \pm 0.004$ \\
    CNN-Transformer & $0.516 \pm 0.031$ & $0.199 \pm 0.019$ & $0.558 \pm 0.029$ \\
    FFCL & $0.595 \pm 0.001$ & $0.302 \pm 0.013$ & $0.596 \pm 0.005$ \\
    ST-Transformer & $0.616 \pm 0.009$ & $0.322 \pm 0.010$ & $0.628 \pm 0.010$ \\
    \midrule
    CHORD-Base & $0.631 \pm 0.009$ & $0.310 \pm 0.023$ & $0.644 \pm 0.018$ \\
    CHORD-Large & $0.643 \pm 0.024$ & $0.346 \pm 0.048$ & $0.665 \pm 0.043$ \\
    \midrule
    \rowcolor{tablegray}
    \multicolumn{4}{l}{\textit{EEG foundation models}} \\
    \midrule
    BIOT & $0.565 \pm 0.003$ & $0.264 \pm 0.002$ & $0.578 \pm 0.003$ \\
    LaBraM-Base & $0.582 \pm 0.015$ & $0.330 \pm 0.024$ & $0.696 \pm 0.020$ \\
    CBraMod & $0.632 \pm 0.015$ & \underline{$0.429 \pm 0.023$} & $0.689 \pm 0.017$ \\
    CSBrain & $0.627 \pm 0.012$ & $0.405 \pm 0.030$ & \underline{$0.710 \pm 0.024$} \\
    REVE-Base & $0.611 \pm 0.013$ & $0.398 \pm 0.026$ & $0.695 \pm 0.032$ \\
    REVE-Large & $0.623 \pm 0.028$ & $0.403 \pm 0.051$ & $0.701 \pm 0.047$ \\
    LUNA-Base & $0.591 \pm 0.008$ & $0.318 \pm 0.016$ & $0.625 \pm 0.021$ \\
    LUNA-Large & $0.596 \pm 0.050$ & $0.280 \pm 0.082$ & $0.617 \pm 0.052$ \\
    LUNA-Huge & $0.634 \pm 0.047$ & $0.332 \pm 0.024$ & $0.666 \pm 0.061$ \\
    EEGMamba & $0.596 \pm 0.007$ & $0.319 \pm 0.023$ & $0.658 \pm 0.025$ \\
    LuMamba-Tiny & $0.609 \pm 0.012$ & $0.333 \pm 0.024$ & $0.671 \pm 0.020$ \\
    \midrule
    CHORD-Base & \underline{$0.653 \pm 0.011$} & $0.357 \pm 0.008$ & $0.693 \pm 0.004$ \\
    CHORD-Large & $\mathbf{0.665 \pm 0.004}$ & $\mathbf{0.437 \pm 0.015}$ & $\mathbf{0.720 \pm 0.018}$ \\
    \bottomrule
  \end{tabular}}
  \captionof{table}{P300 detection. Best in \textbf{bold}; second-best \underline{underlined}.}
  \label{tab:full_p300}
  \par\bigskip}]

\section{Limitations and Future Work}
\label{app:limitations}

Although CHORD achieves competitive performance across a broad range of
clinical and BCI tasks, our work still has several limitations that motivate
future work.
First, while CHORD scales linearly with sequence length and remains efficient
on substantially longer sequences, the evaluation protocols commonly adopted in
recent foundation-model studies, including ours, are still largely limited to
relatively short task-specific windows. Extending benchmarks toward genuinely
long recordings, such as overnight polysomnography or long-term epilepsy
monitoring, would clarify when long-range temporal context benefits downstream
decoding and is therefore an important direction for future EEG
foundation-model research.
Second, although our pretraining corpus spans clinical, sleep, motor,
cognitive, and affective recordings, it is dominated by routine clinical
recordings acquired with low-density montages. High-density research montages
are therefore comparatively underrepresented, which is consistent with the
smaller margins observed on the small BCI datasets whose layouts appear rarely
during pretraining. Extending pretraining and validation to better-balanced,
prospectively collected multi-site corpora, together with training strategies
that explicitly compensate for corpus imbalance, is therefore important for
generalization across real-world acquisition conditions.
Third, although our scaling analysis indicates that performance has not yet
saturated with additional pretraining data or encoder capacity, limited
computational resources confine this analysis to the evaluated range. We
therefore plan to study larger-scale pretraining and higher-capacity
architectures that retain computational efficiency.
Finally, CLC couples latent channels through a single shared core, and richer
coupling mechanisms are a natural next step, trading additional expressiveness
against computational cost. We believe that pursuing
these directions, together with benchmarks and corpora that better reflect
real-world recording conditions, will be essential to advancing foundation
models for EEG.

\end{document}